\documentclass[runningheads]{llncs}
\usepackage[T1]{fontenc}
\usepackage{graphicx}
\usepackage[export]{adjustbox}
\usepackage{cite}
\usepackage{amsmath,amssymb,amsfonts}
\usepackage{algorithmic}
\usepackage{textcomp}
\usepackage{amssymb} 
\usepackage{multirow}
\usepackage{hyperref}
\usepackage{url}
\usepackage{float}
\usepackage{xcolor}
\usepackage{paralist}

\usepackage{enumitem}
\usepackage{subcaption}
\usepackage{tabularx}
\usepackage{booktabs}
\usepackage{seqsplit}

\usepackage{hyperref}
\usepackage{color}

\hypersetup{                    
  colorlinks,
  linkcolor={blue!90!black},
  citecolor={red!70!black},
  urlcolor={blue!70!black}
}

\begin{document}
\title{Adversarial Transferability\\as a Layerwise Representation Probe\\in Robust Deep Neural Networks}
%
%
\author{Kyle West \and
Theodor Schnitzler \and
Bastian Küppers \and
Misha Glazunov}
\authorrunning{West et al.}
%
\institute{Department of Advanced Computing Sciences,\\ Maastricht University, The Netherlands\\
\email{\href{mailto:k.west@student.maastrichtuniversity.nl}{k.west@student.maastrichtuniversity.nl}\\
\href{mailto:theodor.schnitzler@maastrichtuniversity.nl}{theodor.schnitzler@maastrichtuniversity.nl}
\href{mailto:b.kuppers@maastrichtuniversity.nl}{b.kuppers@maastrichtuniversity.nl}
\href{mailto:mikhail.glazunov@maastrichtuniversity.nl}{mikhail.glazunov@maastrichtuniversity.nl}}}

\maketitle              
\begin{abstract}
Deep Neural Networks (DNNs) have achieved strong performance on image classification tasks; however, they remain highly vulnerable to adversarial examples --- small, often imperceptible, perturbations that can cause confident misclassification. A particularly important related phenomenon is adversarial transferability: adversarial examples crafted for one model can also frequently fool other models trained for the same task, even when these models have different architectures or training procedures. Transferability suggests that different models may share internal representations that are exploited by the same perturbations.
In this paper, we adopt this perspective as motivation to use transferability as a tool for representation analysis. Rather than asking only whether models fail, we ask what this shared failure reveals about the representations learned inside the models, with an emphasis on robust models. If two models are fooled by the same perturbations, this may indicate alignment in their latent spaces.
We quantify the correlation between representational similarity and adversarial transferability, and conduct a comprehensive empirical evaluation. In essence, our work constitutes a systematic investigation into the relationship
between layerwise representational similarity and adversarial transferability.

\end{abstract}

\section{Introduction}



Despite their strong performance on image classification, Deep Neural Networks (DNNs)
remain susceptible to adversarial examples: small, often imperceptible input
perturbations that reliably induce confident misclassification
\cite{szegedy2014intriguing,goodfellow2015fgsm}. When adversarial examples were initially
studied it was clear that this vulnerability may not stay confined to a single network. A perturbation crafted to fool one classifier
frequently fools others as well, even when those models differ in architecture, depth,
or training procedure. This phenomenon, known as adversarial transferability, has since
become a consequential property of adversarial examples in practice: it
is what makes black-box attacks feasible, since an attacker need not have access to the
target model at all, only to a surrogate model that shares its vulnerabilities.

Transferability has largely been studied and measured as a security property, quantified
in terms of attack success rates or the transfer distance between examples. Comparatively
less attention has been paid to what transferability implies about the models themselves.
When two networks are reliably fooled by the same perturbation, this may not be merely an
inconvenient shared weakness; it suggests that the perturbation is exploiting something
the two models have in common. Since the perturbation is derived directly from a model's
internal gradients, its transferability is, in effect, a signature of overlap between the
two models' internal decision boundaries --- and, by extension, a possible signature of
similarity in their learned representations.

In this paper, we take this connection as our starting point and use adversarial
transferability as a probe into representation similarity, rather than treating it solely
as a robustness concern. If two models are fooled by the same perturbations, this may
indicate that their internal representations are aligned, despite differences in
architecture or training. Prior work has separately developed tools for quantifying
similarity via transfer-based attacks and tools for directly comparing learned
representations layer by layer; we bring these two threads together in this paper. This
paper contributes a systematic investigation into the relationship between layer-wise
representational similarity and adversarial transferability, using Centered Kernel
Alignment (CKA)~\cite{kornblith2019cka} and Similarity by Attack Transferability
(SAT)~\cite{hwang2024sat} as complementary lenses on the same underlying model pairs.
Concretely, our contributions are as follows.

\begin{enumerate}[leftmargin=1.8em, itemsep=1em]
    \item Showing that the relationship between layerwise representational similarity and adversarial transferability is depth-dependent rather than uniform.
    \item Identifiying the importance of directionality in transferability through employing a directional transferability matrix.
    \item We argue for and demonstrate, through thorough analysis on robust models on multiple datasets and norms, the value of combining a representational metric (CKA) with a behavioral, attack-based metric (SAT and directional transferability matrix), showing that the two capture complementary aspects of model similarity that are best understood jointly rather than in isolation.
\end{enumerate}

\section{Related Work}

Adversarial examples are inputs deliberately manipulated by an attacker, often with small perturbations, to induce incorrect predictions in machine-learning inputs~\cite{szegedy2014intriguing, goodfellow2015fgsm}.
Research has studied the practical relevance of such attacks to a broad range of application domains, including autonomous driving~\cite{eykholt2018robust,lovisotto2021slap}, speech recognition~\cite{zhang2017dolphinattack,schoenherr-19-psychoacoustic,schoenherr-20-imperio}, or malware detection~\cite{li2023black,lucas2023adversarial}.
An important concern is driven by observations that adversarial examples crafted for one particular model can also fool other models, which is referred to as \emph{attack transferability}~\cite{liu2016delving}.


There are many state-of-the-art layerwise probing methods. CCA, SVCCA, PWCCA \cite{morcos2018insightsrepresentationalsimilarityneural,raghu2017svccasingularvectorcanonical,morcos2018insightsrepresentationalsimilarityneural} were all considered, but are all more permissive and sensitive to small variance than \emph{Centered Kernel Alignment (CKA)}. CKA is invariant to orthogonal transformation and isotropic scaling but not to arbitrary invertible linear transformations, and this narrower invariance class is what makes it robust to noise while still capturing meaningful similarity.

More recent work into evaluation methods, such as procrustes \cite{williams2022generalizedshapemetricsneural}, are designed to address weaknesses CKA still has. Procrustes provides values relating to geometric alignment metric, but not a similarity score bounded between 0 and 1. Additionally, CKA is a popular metric making it useful for comparing to other work. Thus, for our paper we decided to use CKA as it is the right metric for our case. The definition of CKA can be found in Appendix \ref{app:CKA}.

CKA is used to measure the similarity between internal representations of the selected models. The purpose of this analysis was not only to observe whether models learn similar features, but also to test whether representation similarity is related to attack-transfer behaviour~\cite{kornblith2019cka}. This connects directly to evaluating whether models with similar internal representations also show stronger attack-transfer similarity.

Research into model representations is studying how similarities in the features learned by different models provides explanations for why and how adversarial examples can transfer across models. \emph{Similarity by Attack Transferability (SAT)} is a metric created to analyze the transferability of examples between models~\cite{hwang2024sat}. To be precise, SAT gives us a way to quantify the transfer similarity of adversarial samples, hence a form of similarity metric. We specify adversarial samples, since these samples created for SAT don't need to fool the model it was created for. The goal of the samples is to test the model being compared. 

To be explicit SAT is defined between two models $A$ and $B$. Adversarial samples are generated for each model, where $x_A$ is generated for model $A$ and $x_B$ is generated for model $B$, along with the intersection of correctly classified adversarial samples by their source models, $X_{AB}$. The transfer behaviour is then evaluated in both directions and transformed into a logarithmic attack-based similarity score:

\begin{multline*}
SAT(A, B) = \log\Biggl(\max\Biggl(\epsilon_s, \frac{100}{2|X_{AB}|} \sum_{x \in X_{AB}}
\bigl(I(A(x_B) \neq y) + I(B(x_A) \neq y)\bigr)\Biggr)\Biggr)
\end{multline*}

Whereas SAT summarises bidirectional attack-transfer similarity between two models, our transferability matrix preserves directionality, recording attack success separately for each source–target pair.  Therefore, the one directional transferability matrix and the SAT matrix offer two different perspectives to understanding model relationships.

\section{Methodology}

\subsection{Directed Transferability Matrix}

Let $A$ be the source model used to generate adversarial examples, and let $B$ be the target model used for evaluation. For an input-label pair $(x_i,y_i)$, the adversarial example generated on model $A$ is written as:
\[
x_i^{\mathrm{adv},A} = \mathcal{A}(f_A, x_i, y_i),
\]
where $\mathcal{A}$ is the attack method. The transferability from $A$ to $B$ is then defined as:
\[
T(A \rightarrow B) =
\frac{1}{N}\sum_{i=1}^{N}
\mathbf{1}\bigl[f_B(x_i^{\mathrm{adv},A}) \neq y_i\bigr].
\]
This value measures how often adversarial examples generated on the source model also fool the target model. Collecting this value for all source-target pairs gives the one directional transferability matrix. Since this matrix is computed from a source model to a target model, $T(A \rightarrow B)$ does not necessarily equal $T(B \rightarrow A)$. In this study, the matrix is used to show source-to-target transfer patterns, while SAT is used as a bidirectional attack-based similarity score between model pairs.

\subsection{CKA Setup}
After the adversarial examples and transferability results are computed, intermediate features are extracted from each model using a fixed set of selected layers. To keep the comparison manageable and consistent across models, a maximum of six representative layers was used.

Two types of CKA analysis are computed. First, layerwise CKA compared matching layer positions between two models, such as layer 1 with layer 1 and layer 2 with layer 2. This gives a direct view of how representation similarity changes across model depth. Second, cross-layer CKA compared every selected layer from one model with every selected layer from the other model. This was used to check whether similar representations appear at shifted depths, which can happen when models have different architectures or training strategies.

After computing CKA, the layerwise scores were grouped into early, middle, and late layer groups. These group-level CKA scores were then compared with  transferability values to test whether higher representation similarity is associated with stronger source-to-target attack transfer. In addition, individual layer correlations were calculated to examine whether specific layers have stronger local relationships with transferability.

\subsection{Correlation Between Transferability and CKA}
The main quantity of interest in this analysis is the layerwise relationship between $T(A \rightarrow B)$ and $CKA_{\ell}(A,B)$. For each layer $\ell$, this relationship can be examined through the following:
\[
\rho_{\ell} = \mathrm{corr}\bigl(\{T(A_i \rightarrow B_i)\}, \{CKA_{\ell}(A_i,B_i)\}\bigr),
\]
where the Pearson correlation is taken over all evaluated model pairs $(A_i,B_i)$. This yields a layerwise profile that can be used to assess at which depth representation similarity is most strongly associated with transferability.

\subsection{Dataset and Benchmark}
Models are selected from RobustBench, which is a standard benchmark for evaluating adversarial robustness. \cite{croce2021robustbench} RobustBench provides pre-trained models that are evaluated under defined datasets, threat models, and perturbation budgets. This makes it suitable for our work because we need a controlled setting to compare adversarial transferability and representation similarity between different models.

The experiments are organised into separate benchmark groups. These groups are CIFAR-10 with the $\ell_\infty$ and $\ell_2$ threat model, CIFAR-100 with the $\ell_\infty$ threat model, and ImageNet with the $\ell_\infty$ threat model. CIFAR-10 and CIFAR-100 are small image classification datasets, while ImageNet is a larger and more complex dataset. \cite{russakovsky2015imagenet, krizhevsky2009learning} Since these datasets have different image sizes and class structures, they cannot be mixed in the same comparison.

The threat model defines the type of adversarial perturbation allowed during the attack. In the $\ell_\infty$ setting, the perturbation is limited by the maximum change allowed for each pixel. In the $\ell_2$ setting, the perturbation is limited by the total Euclidean size of the change. In this project, the perturbation budget is $\epsilon = 8/255$ for CIFAR-10 and CIFAR-100 under $\ell_\infty$, $\epsilon = 0.5$ for CIFAR-10 under $\ell_2$, and $\epsilon = 4/255$ for ImageNet under $\ell_\infty$.

For the ImageNet-$\ell_\infty$ experiment, we used a 1,000-image subset from the ImageNet/ILSVRC validation set~\cite{russakovsky2015imagenet}, accessed through the Kaggle ImageNet Object Localization Challenge dataset~\cite{kaggle_imagenet_localization}. The same subset was used across all ImageNet models to ensure a fair comparison while reducing computational and data-transfer cost.

For this reason, each benchmark group is evaluated separately. This separation is important because the transferability, CKA, their correlation, and SAT results should only be compared between models that share the same dataset, threat model, and perturbation budget. This keeps the experimental comparison fair and avoids drawing conclusions from incompatible model groups. 

The selected models can be found in Appendix \ref{app:models}, and are grouped according to the dataset, threat model, and perturbation budget. The selected models include different architectures, robustness levels, and training strategies in order to study how these factors may affect adversarial transferability.



\section{Experimental Results}

\subsection{CKA-Transferability Correlation}

\begin{figure}[tb]
    \begin{subfigure}[b]{0.48\columnwidth}
        \centering
        \includegraphics[width=\columnwidth]{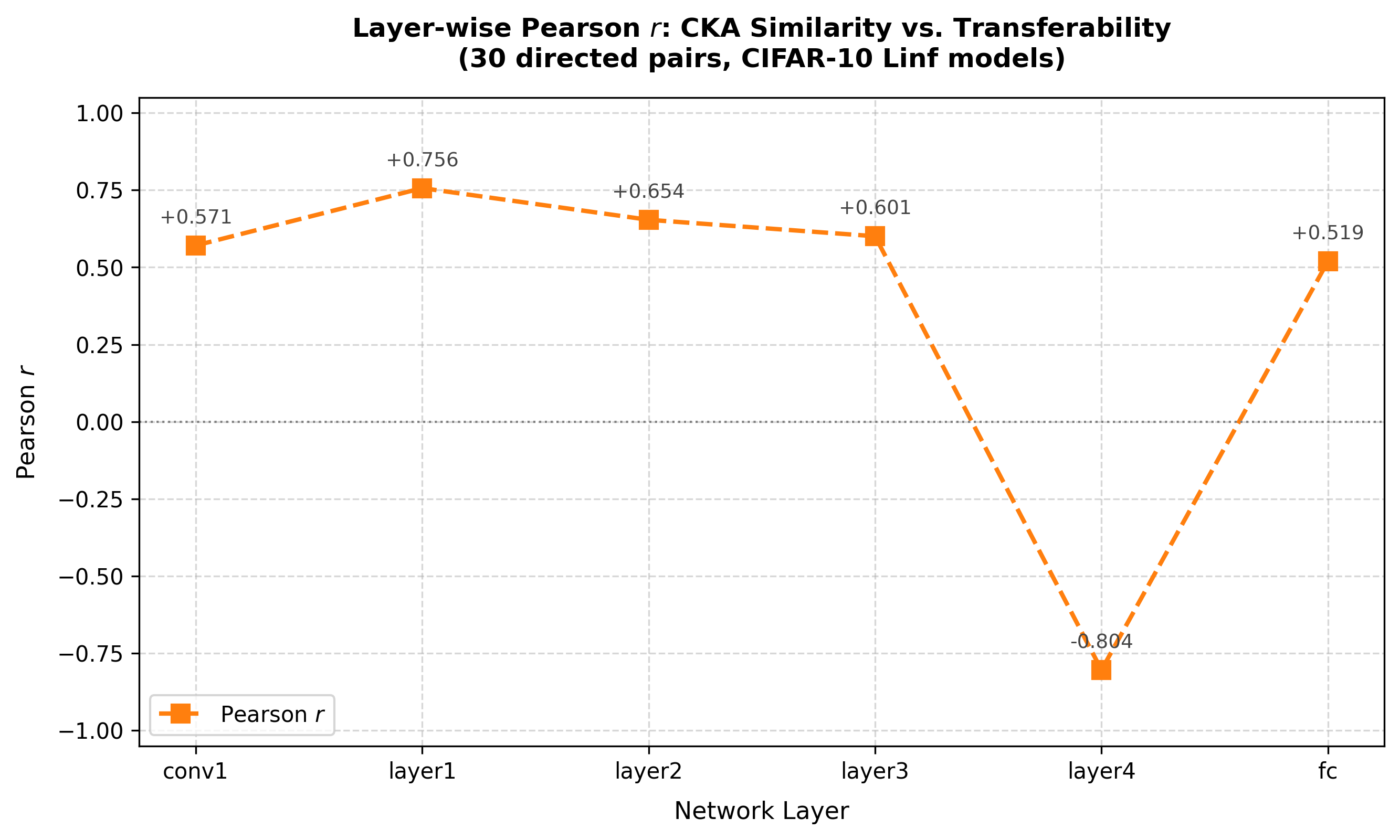}
        \caption{CIFAR-10 $\ell_\infty = 8/255$ models from Table~\ref{tab:cifar10_linf_models}.}
        \label{fig:cifar10-linf-correlation}
    \end{subfigure}
    \hfill
    \centering
    \begin{subfigure}[b]{0.48\columnwidth}
        \centering
        \includegraphics[width=\textwidth]{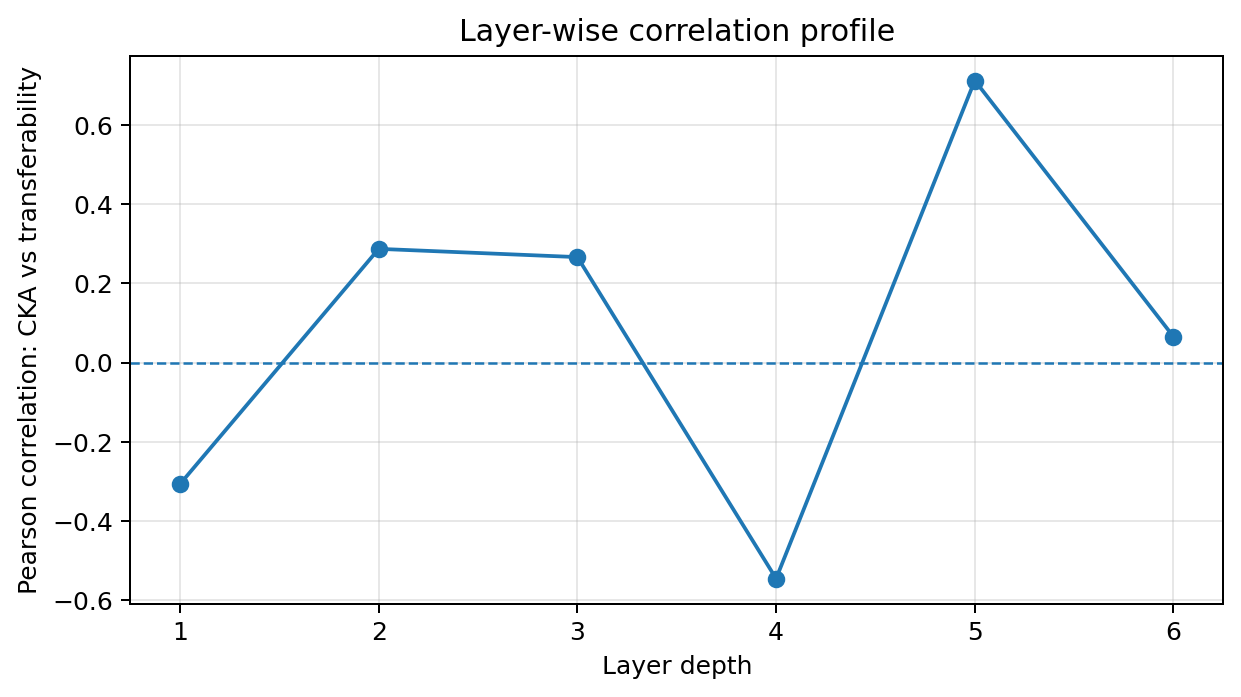}
        \caption{CIFAR-10, $\ell_2 = 0.5$ models from Table \ref{tab:cifar10_l2_models}.}
        \label{fig:cifar10-l2-layer-corr}
    \end{subfigure}
    \hfill
    \centering
    \begin{subfigure}[b]{0.48\columnwidth}
        \centering
        \includegraphics[width=\textwidth]{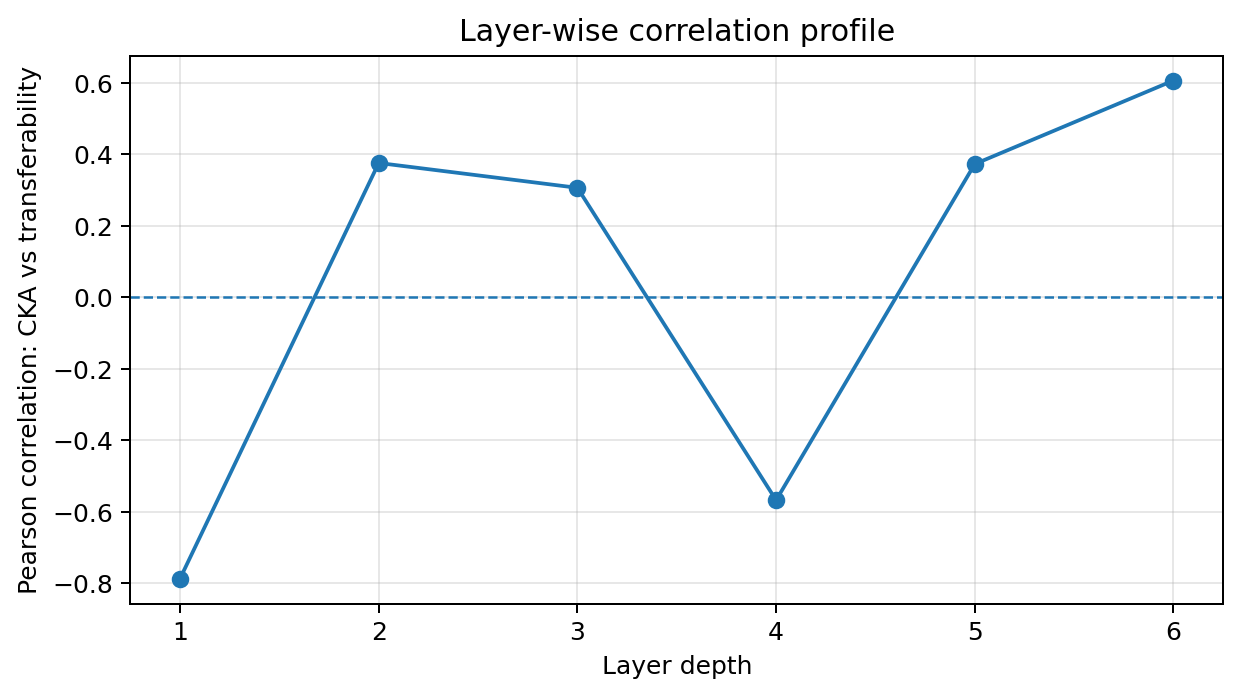}
        \caption{CIFAR-100, $\ell_\infty = 8/255$ models from Table \ref{tab:cifar100_linf_models}.}
        \label{fig:cifar100_cka_transfer_profile}
    \end{subfigure}
    \hfill
    \centering
    \begin{subfigure}[b]{0.48\columnwidth}
        \centering
        \includegraphics[width=\textwidth]{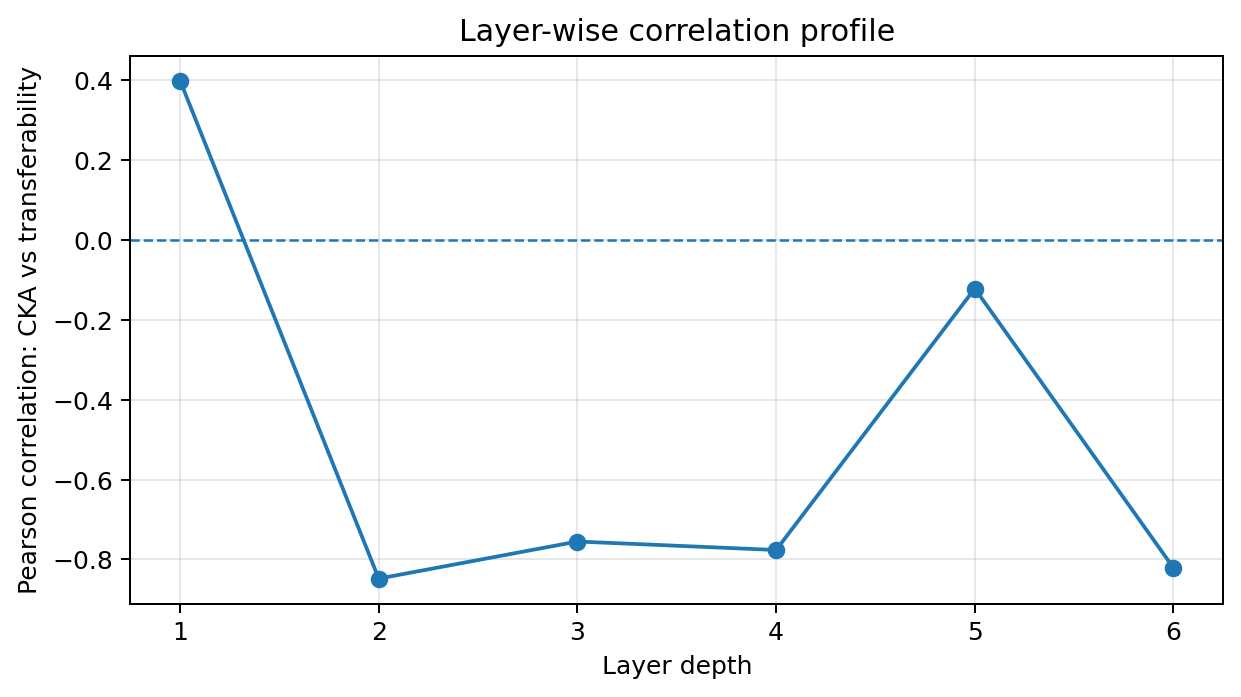}
        \caption{ImageNet, $\ell_\infty = 4/255$ models from Table \ref{tab:imagenet_linf_models}.}
        \label{fig:imagenet_cka_transfer_profile}
    \end{subfigure}
    \hfill
    \caption{Layer correlation profiles for each threat model. Model details found in their tables.}
    \label{fig:cka-layer-correlations}
\end{figure}

\subsubsection{CIFAR-10, \texorpdfstring{$\ell_\infty = 8/255$}{l-infinity = 8/255}}

Six CIFAR-10 $\ell_\infty$ robust models from Table~\ref{tab:cifar10_linf_models} were used to construct all $n(n-1) = 30$ directed model pairs. Layerwise Pearson correlation was computed between CKA representational similarity and adversarial transferability at each of six network stages (conv1, layer1-4, fc). The resulting profile is shown in Figure~\ref{fig:cifar10-linf-correlation}. Across conv1 through layer3 and the fc layer, the correlation is positive, ranging from $r = +0.519$ (fc) to $r = +0.756$ (layer1). This indicates that models with more similar representations at those stages generally produce more transferable adversarial examples. Layer 4, however, produces a sharp inversion: Pearson $r = -0.804$. This means that among the 30 directed pairs, those with the highest CKA similarity at the deepest convolutional stage consistently show the lowest adversarial transfer. Pairs with the lowest CKA similarity at that stage show the highest transfer. This result runs directly against the trend observed at every other layer.


\subsubsection{CIFAR-10, \texorpdfstring{$\ell_2 = 0.5$}{l2 = 0.5}}

Figure~\ref{fig:cifar10-l2-layer-corr} shows the layerwise correlation between CKA similarity and transferability. It shows that the relationship between representation similarity and transferability changes across depth. Layer 4 has a negative correlation of approximately $\rho=-0.56$, meaning that model pairs with higher CKA similarity at this layer tend to have lower transferability. This contradicts the simple assumption that more similar representations should produce stronger transfer.

More specifically, the result at layer 4 shows that representation similarity at this depth is not a reliable positive predictor of transferability. For the evaluated CIFAR-10 $\ell_2$ model pairs, higher CKA similarity at this layer is associated with weaker transfer rather than stronger transfer. Therefore, the layer 4 result should be interpreted as evidence that the CKA-transferability relationship is layer-dependent, rather than uniformly positive across the network.

Layer 5 shows the opposite pattern. At this depth, the correlation becomes strongly positive, with $\rho \approx 0.71$. This suggests that similarity at a later representation stage may be more closely related to transferable adversarial directions. The contrast between layer 4 and layer 5 is more important than the average CKA score, because it shows that representation similarity can have different meanings at different depths. A single global CKA value would hide this change in behaviour.

Figure~\ref{fig:cifar10-l2-group-corr} shows the grouped CKA correlations for early, middle, late, and mean layerwise CKA.


\subsubsection{CIFAR-100, \texorpdfstring{$\ell_\infty = 8/255$}{l-infinity = 8/255}}

Figure~\ref{fig:cifar100_cka_transfer_profile} values show a similar pattern to CIFAR-10 $\ell_2 = 0.5$, but with stronger correlation values. This suggests a similar pattern to CIFAR-10 $\ell_2 = 0.5$ as well.

Figure~\ref{fig:cifar100_cka_group_correlations} shows the CKA-transferability correlations across-layer groups. The correlations are small overall. The early and late layer groups are positive, while the middle layer group is negative.


\subsubsection{ImageNet, \texorpdfstring{$\ell_\infty = 4/255$}{l-infinity = 4/255}}

The values from figure~\ref{fig:imagenet_cka_transfer_profile} show a very different set of values. Instead of seeing a large decrease in correlation at layer 4, we increase in correlation at layer 5. This result informs us of how dataset dependent these methods are.

Figure~\ref{fig:imagenet_cka_group_correlations} shows that all CKA-transferability correlations are close to zero across the layer groups. This indicates that there is no clear strong relationship between layer-group CKA similarity and transferability for the ImageNet experiment.

\subsubsection{CKA and Saliency Similarity on CIFAR-10, $\ell_\infty = 8/255$}
\begin{figure}[tb]
    \centering
    \includegraphics[width=\columnwidth]{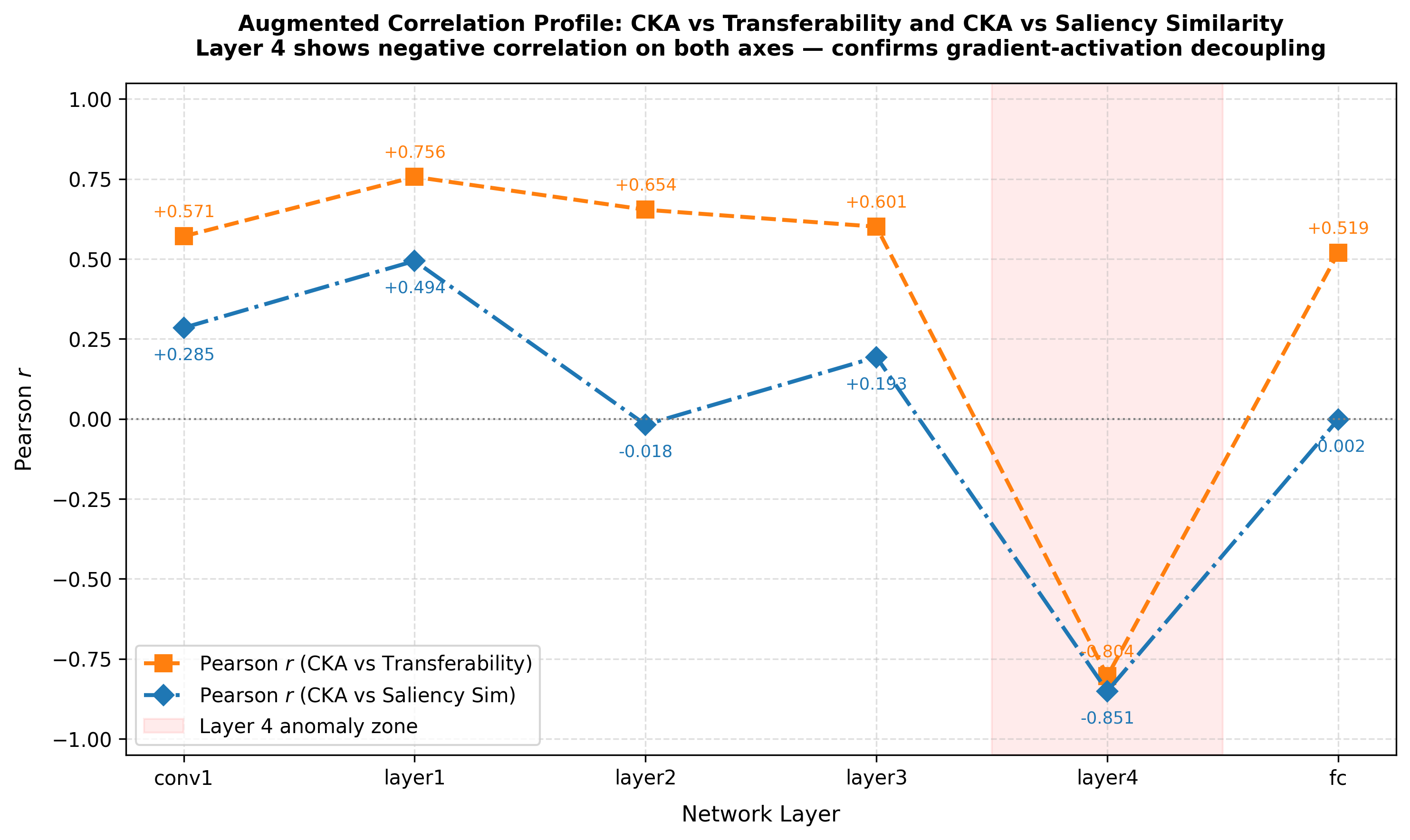}
    \caption{Pearson correlation comparison for CKA to transferability and salliency similarity. Using the CIFAR-10 $\ell_\infty$ models from Table~\ref{tab:cifar10_linf_models}.}
    \label{fig:augmented_profile}
\end{figure}

To investigate which pairs are responsible for the $r = -0.804$ anomaly at layer 4, each of the 30 directed pairs was classified by its position in the CKA $S_4$ transfer space. Using thresholds of CKA $> 0.60$ with T $< 0.45$, and CKA $< 0.45$ with T $> 0.65$, 15 pairs were identified as unambiguous negative-correlation drivers. 7 pairs in the high-CKA / low-transfer quadrant and 8 in the low-CKA / high-transfer quadrant. GradCAM diagnostics were run on all 15 pairs to examine the gradient-weighted saliency maps at layer 4. Using the directed pair Sehwag2021\_R18 $\rightarrow$ Wang2023\_WRN28 (CKA $S_4 = 0.7486$, T $= 0.2325$) shown in Figure \ref{fig:gradcam-demo1}, the spatial cosine similarity between the two layer 4 saliency maps is $0.5608$, indicating only moderate alignment of gradient attention despite high representational similarity. Sehwag2021\_R18 produces a full-image heatmap with entropy $H = 6.78$, while Wang2023\_WRN28 produces a more concentrated heatmap with entropy $H = 5.65$. Wang2023\_WRN28 shows noticeably higher spatial concentration around the cat's upper body. The entropy divergence between the two maps is $1.13$, confirming that despite arriving at similar layer 4 activations (CKA $= 0.7486$), the two models weight entirely different spatial regions during classification. So the adversarial perturbation computed under one model's gradient field does not align with the other's, yielding a transfer of only $0.2325$. The remaining 14 representative examples are available in the appendix, see Appendix~\ref{app:appendix_gradcam}.

The augmented correlation profile in Figure~\ref{fig:augmented_profile} extends the layerwise analysis. For the same 30 directed pairs, the Pearson correlation between CKA $S_4$ and saliency similarity at each layer alongside the original CKA-transferability correlation is computed. At layer 4, the CKA-saliency similarity correlation reaches $r = -0.851$, slightly more negative than the CKA-transferability correlation of $r = -0.804$. This means that among all 30 pairs, layer 4 CKA is associated with lower spatial cosine similarity between the two models' saliency maps. At all other layers, the CKA-saliency similarity correlation is substantially weaker and fluctuates between $-0.018$ and $+0.494$, with no consistent direction. This makes layer 4 the only stage at which the two correlations converge on the same strongly negative signal simultaneously. The GradCAM diagnostics directly validated the alignment between the two negative correlations at layer 4 on the 15 driver pairs.
\subsection{SAT and One Directional Transfer Matrices}
\subsubsection{CIFAR-10, \texorpdfstring{$\ell_2 = 0.5$}{l2 = 0.5}}

\begin{figure}[tb]
    \centering
    \begin{subfigure}[b]{0.48\columnwidth}
        \centering
        \includegraphics[width=\textwidth]{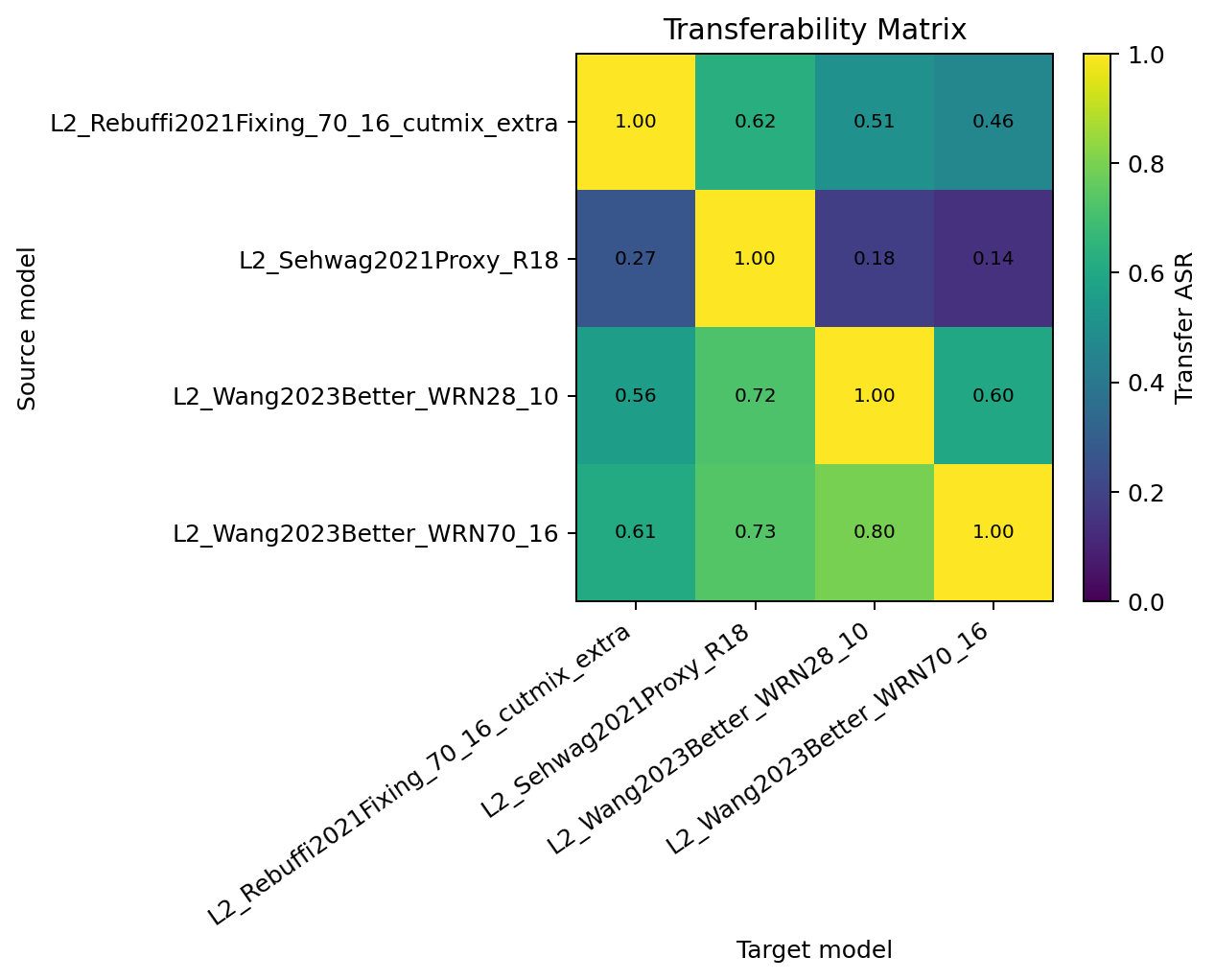}
        \caption{Transferability matrix}
        \label{fig:cifar10-l2-transfer-matrix}
    \end{subfigure}
    \hfill
    \begin{subfigure}[b]{0.48\columnwidth}
        \centering
        \includegraphics[width=\textwidth]{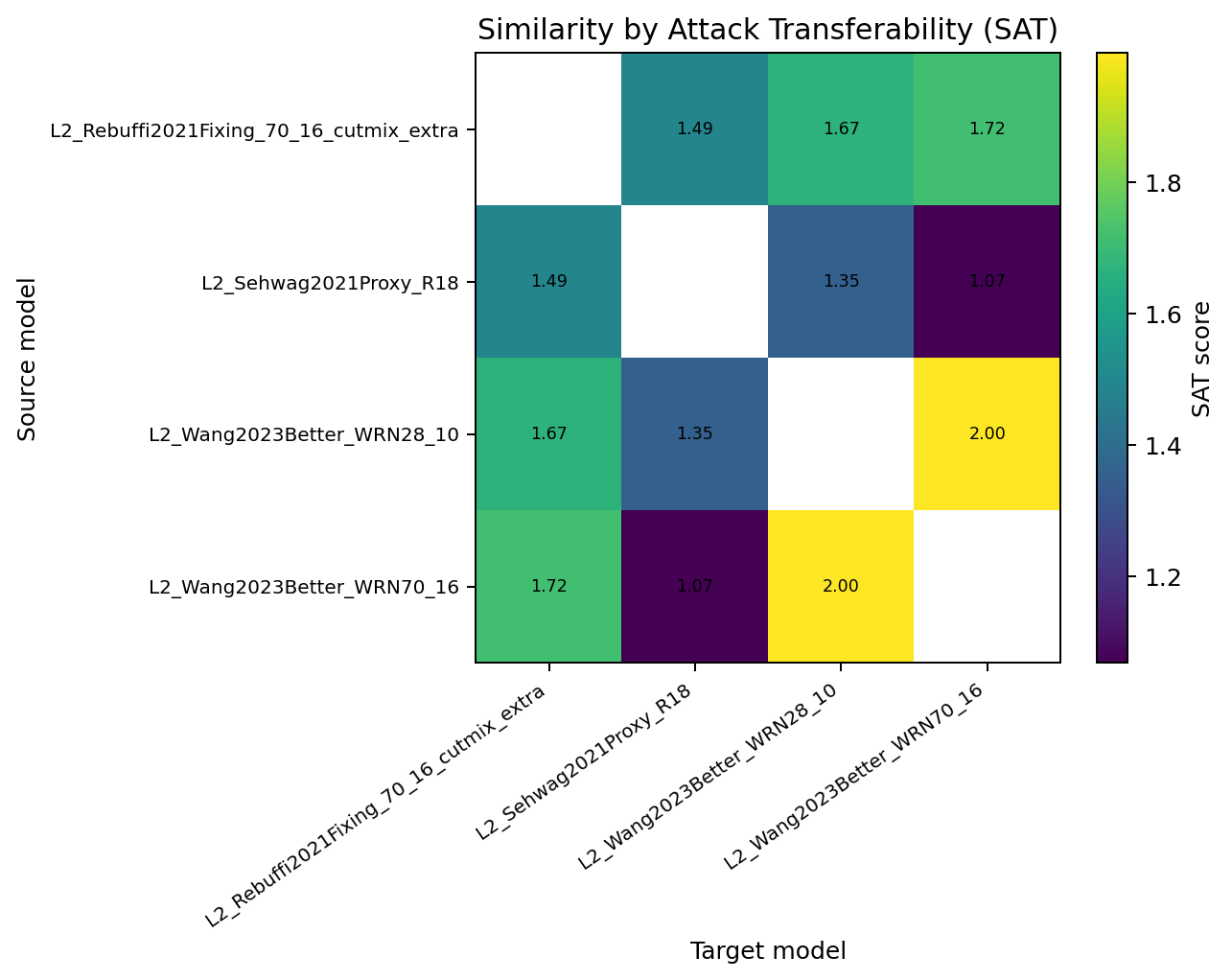}
        \caption{SAT matrix}
        \label{fig:cifar10-l2-sat-matrix}
    \end{subfigure}
    \vspace{-0.25cm}
    \caption*{CIFAR-10, $\ell_2 = 0.5$, models from Table~\ref{tab:cifar10_l2_models}.}
    \vspace{0.1cm}
    \label{fig:cifar10-l2-transfer-sat}
    \begin{subfigure}[b]{0.48\columnwidth}
        \centering
        \includegraphics[width=\textwidth]{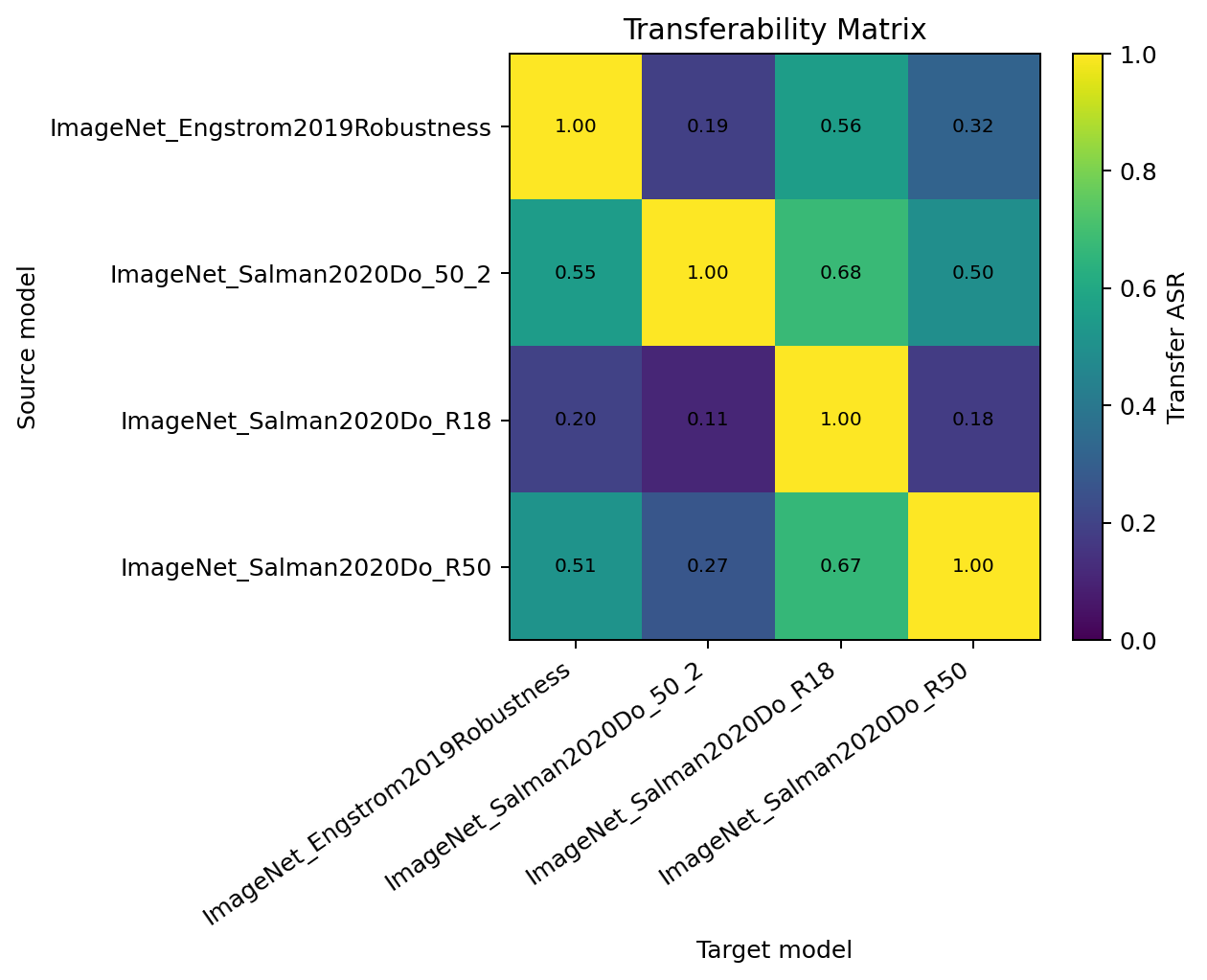}
        \caption{Transferability matrix}
        \label{fig:imagenet-transfer-matrix}
    \end{subfigure}
    \hfill
    \begin{subfigure}[b]{0.48\columnwidth}
        \centering
        \includegraphics[width=\textwidth]{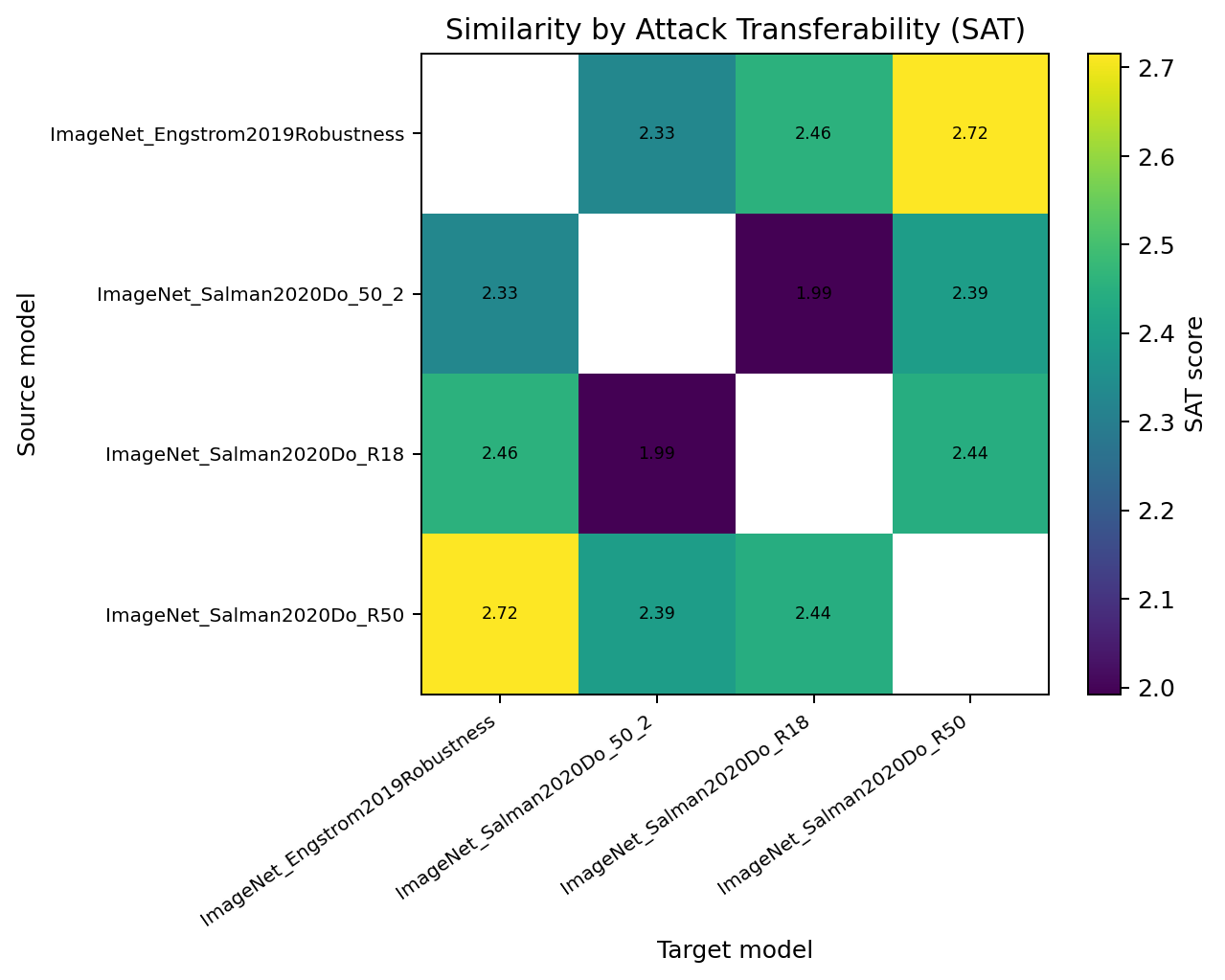}
        \caption{SAT matrix}
        \label{fig:imagenet-sat-matrix}
    \end{subfigure}
    \vspace{-0.25cm}
    \caption*{Imagenet, $\ell_\infty$. Models from Table~\ref{tab:imagenet_linf_models}.}
    \caption{Transferability and SAT matrices}
    \label{fig:imagenet-transfer-sat}
\end{figure}

The main observation from Figure~\ref{fig:cifar10-l2-transfer-matrix} is that transferability depends strongly on the source-target pair. For example, adversarial examples generated on \textit{Wang2023Better\_ WRN70\_16} transfer strongly to \textit{Wang2023Better\_WRN28\_10}, with a transfer value of $0.80$. However, the reverse direction is lower, with transfer from \textit{WRN28\_10} to \textit{WRN70\_16} equal to $0.60$. This shows that transferability is not only a property of a model pair, but also of the source-target direction.

The most interesting asymmetry involves \textit{Sehwag2021Proxy\_R18}. This model receives relatively strong transfer from the WideResNet models, especially from \textit{Wang2023Better\_WRN70\_16} and \textit{Wang2023Better\_WRN28\_10}. However, adversarial examples generated on \textit{Sehwag2021Proxy\_R18} transfer weakly back to the WideResNet models. For example, transfer from \textit{Sehwag\_R18} to \textit{WRN70\_16} is only $0.14$, while transfer from \textit{WRN70\_16} to \textit{Sehwag\_R18} is $0.73$.

This suggests that \textit{Sehwag2021Proxy\_R18} behaves more like a transfer target than a strong transfer source. In other words, its decision boundary can be crossed by perturbations found on the WideResNet models, but the perturbations found on \textit{Sehwag\_R18} do not align well with the decision boundaries of the WideResNet models. This shows that transferability cannot be summarised by one benchmark-level average. The source model, target model, and transfer direction all matter.

Figure~\ref{fig:cifar10-l2-sat-matrix} shows the SAT matrix for the same benchmark. While the transferability matrix keeps the source and target roles explicit, SAT gives an attack-based similarity score for model pairs. Therefore, SAT is useful for identifying pairs that share stronger bidirectional attack-transfer behaviour.

\subsubsection{CIFAR-100, \texorpdfstring{$\ell_\infty = 8/255$}{l-infinity = 8/255}}

\begin{figure}[tb]
    \centering
    \begin{subfigure}[b]{0.48\columnwidth}
        \centering
        \includegraphics[width=\textwidth]{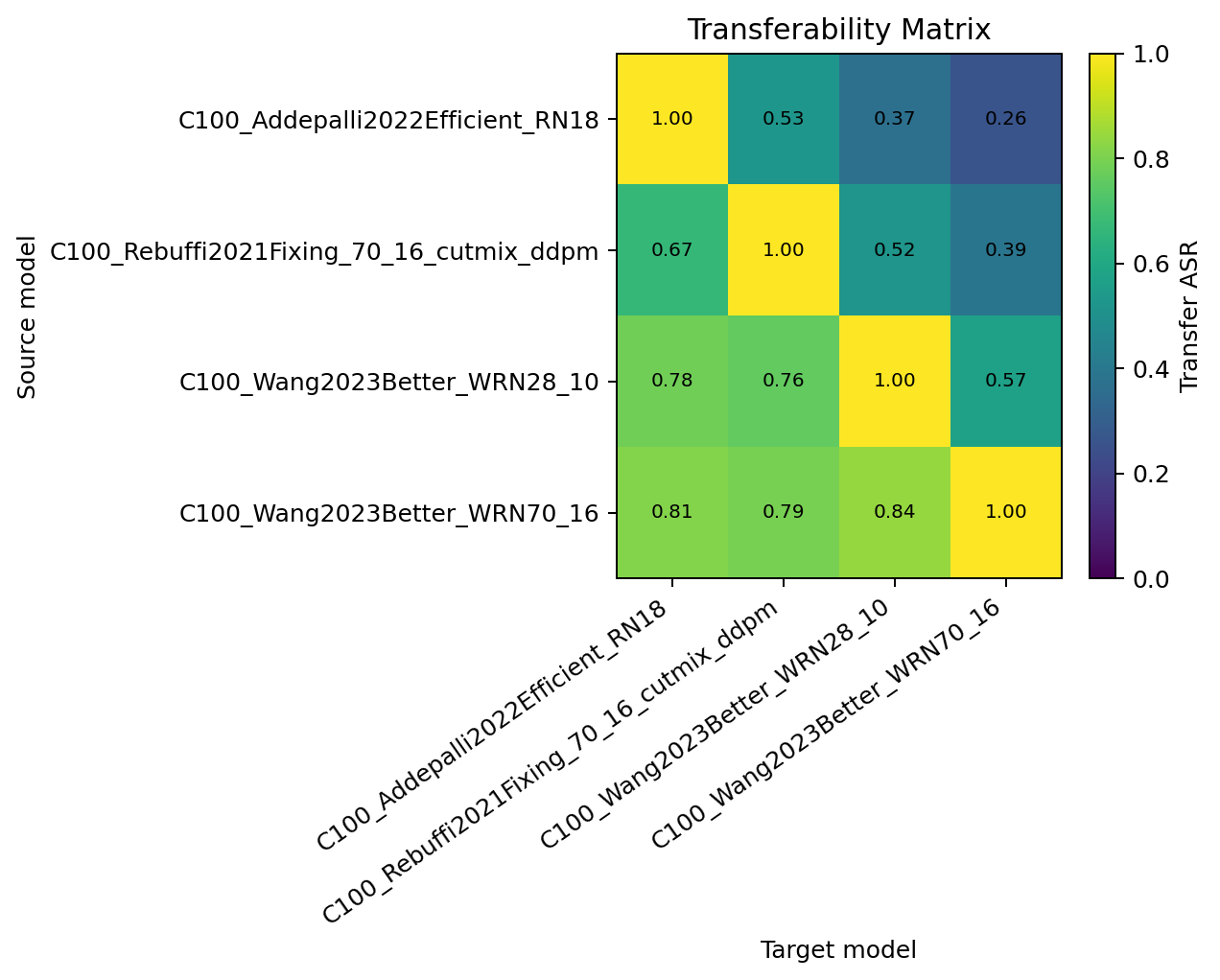}
        \caption{Transferability matrix}
        \label{fig:cifar100-transfer-matrix}
    \end{subfigure}
    \hfill
    \begin{subfigure}[b]{0.48\columnwidth}
        \centering
        \includegraphics[width=\textwidth]{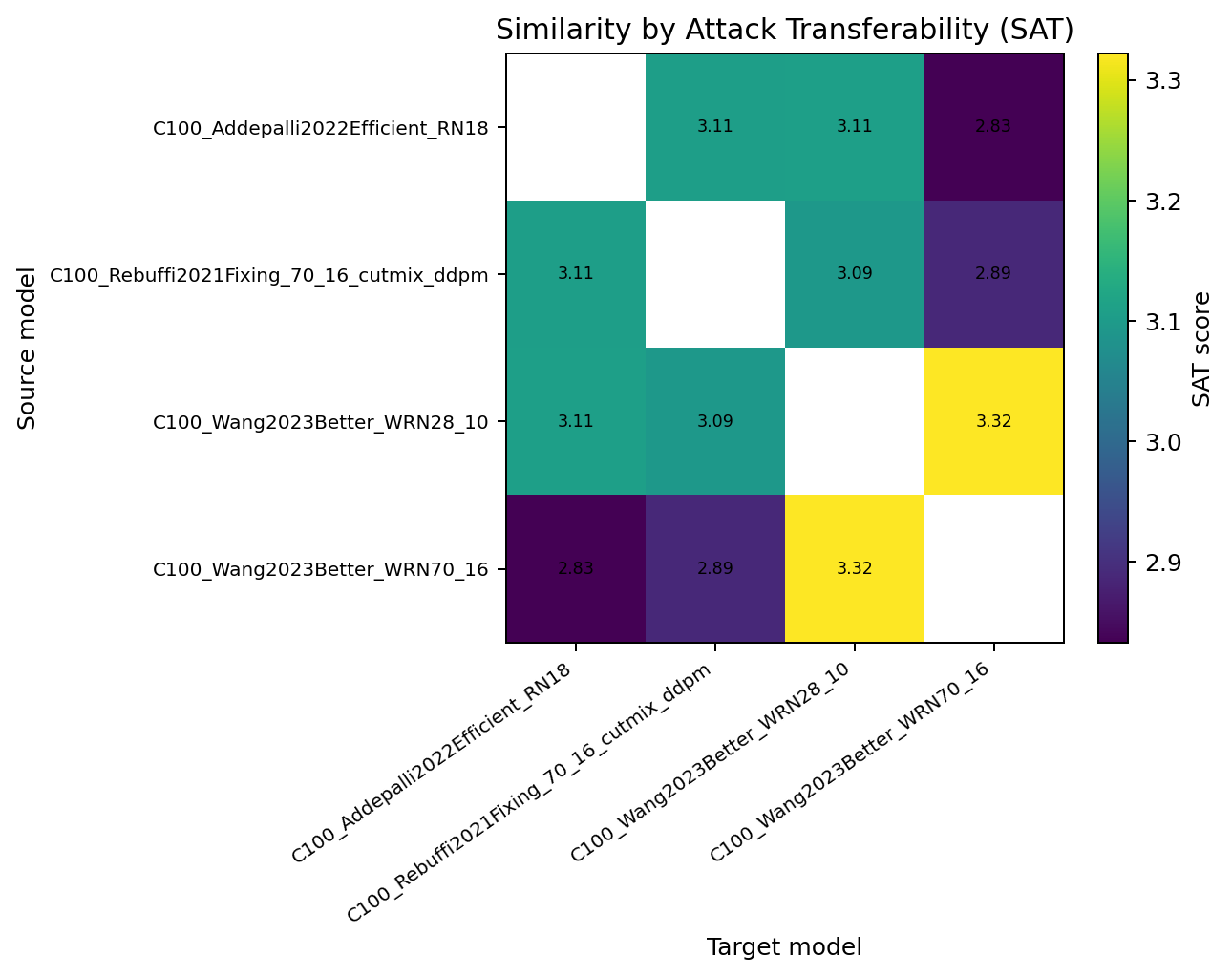}
        \caption{SAT matrix}
        \label{fig:cifar100-sat-matrix}
    \end{subfigure}
    \caption{Transferability, SAT matrices for CIFAR-100, $\ell_\infty$. Models from Table \ref{tab:cifar100_linf_models}.}
    \label{fig:cifar100-transfer-sat}
    
\end{figure}

The transfer values from Figure~\ref{fig:cifar100-transfer-matrix} are not uniform across the matrix, which means that some source models transfer more strongly to specific target models than to others. The Wang WRN-70-16 and Wang WRN-28-10 models show relatively high transferability values compared with several other pairs, while transfer involving the ResNet-18 model is lower in multiple cells.

Figure~\ref{fig:cifar100-sat-matrix} shows the highest SAT value appears between the Wang WRN-70-16 and Wang WRN-28-10 models. This is consistent with the transferability matrix, where this pair also shows relatively high transfer values. Other model pairs show lower SAT values, including pairs involving the ResNet-18 model.

\subsubsection{ImageNet, \texorpdfstring{$\ell_\infty = 4/255$}{l-infinity = 4/255}}

Figure~\ref{fig:imagenet-transfer-matrix} shows a pattern consistent with the previous observations. Yet, overall the transferability is much weaker in general. This could a result of ImageNet being a much more diverse dataset. Figure~\ref{fig:imagenet-sat-matrix} shows SAT values differ across model pairs, with some consistency to the transferability matrix.
\subsection{Pairwise Layerwise Representation Analysis}

\subsubsection{CIFAR-10, \texorpdfstring{$\ell_2 = 0.5$}{l2 = 0.5}}

\begin{figure}
    \begin{subfigure}[b]{0.48\columnwidth}
        \centering
        \includegraphics[width=\columnwidth]{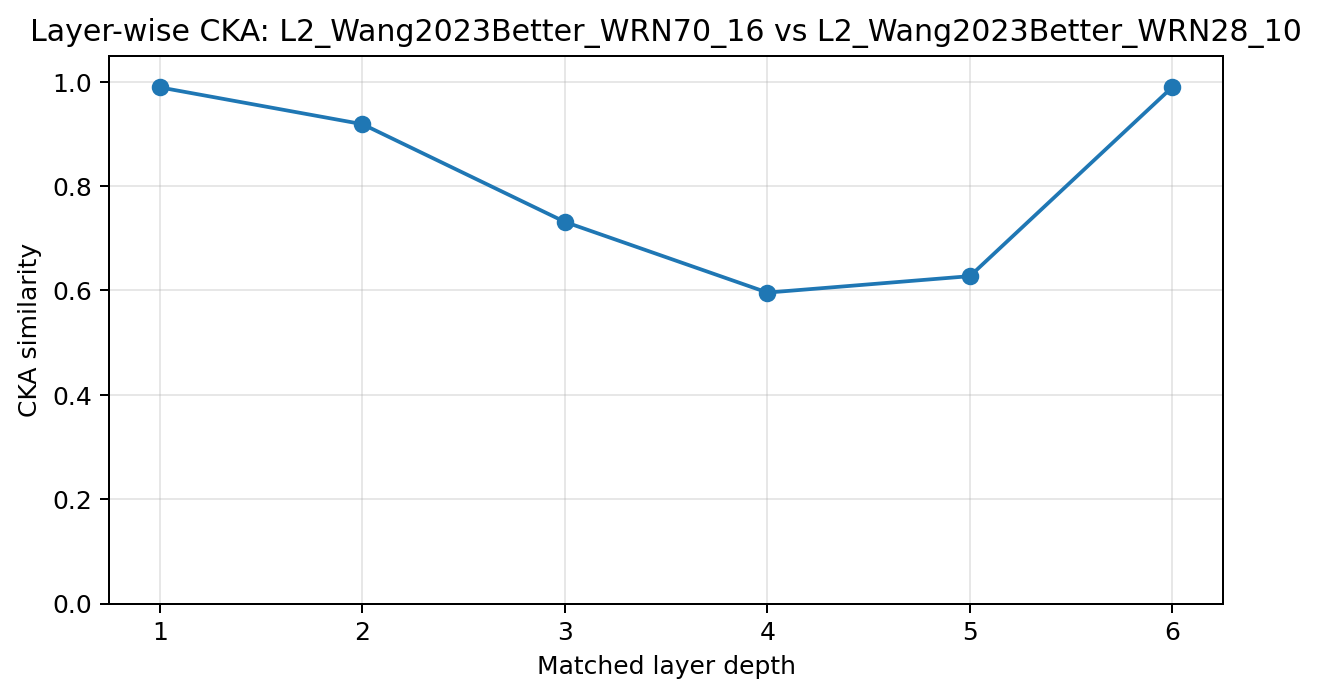}
        \caption{CIFAR-10 $\ell_2 = 0.5$, layerwise}
        \label{fig:cifar10-l2-pairwise-cka}
    \end{subfigure}
    \begin{subfigure}[b]{0.48\columnwidth}
        \centering
        \includegraphics[width=\columnwidth]{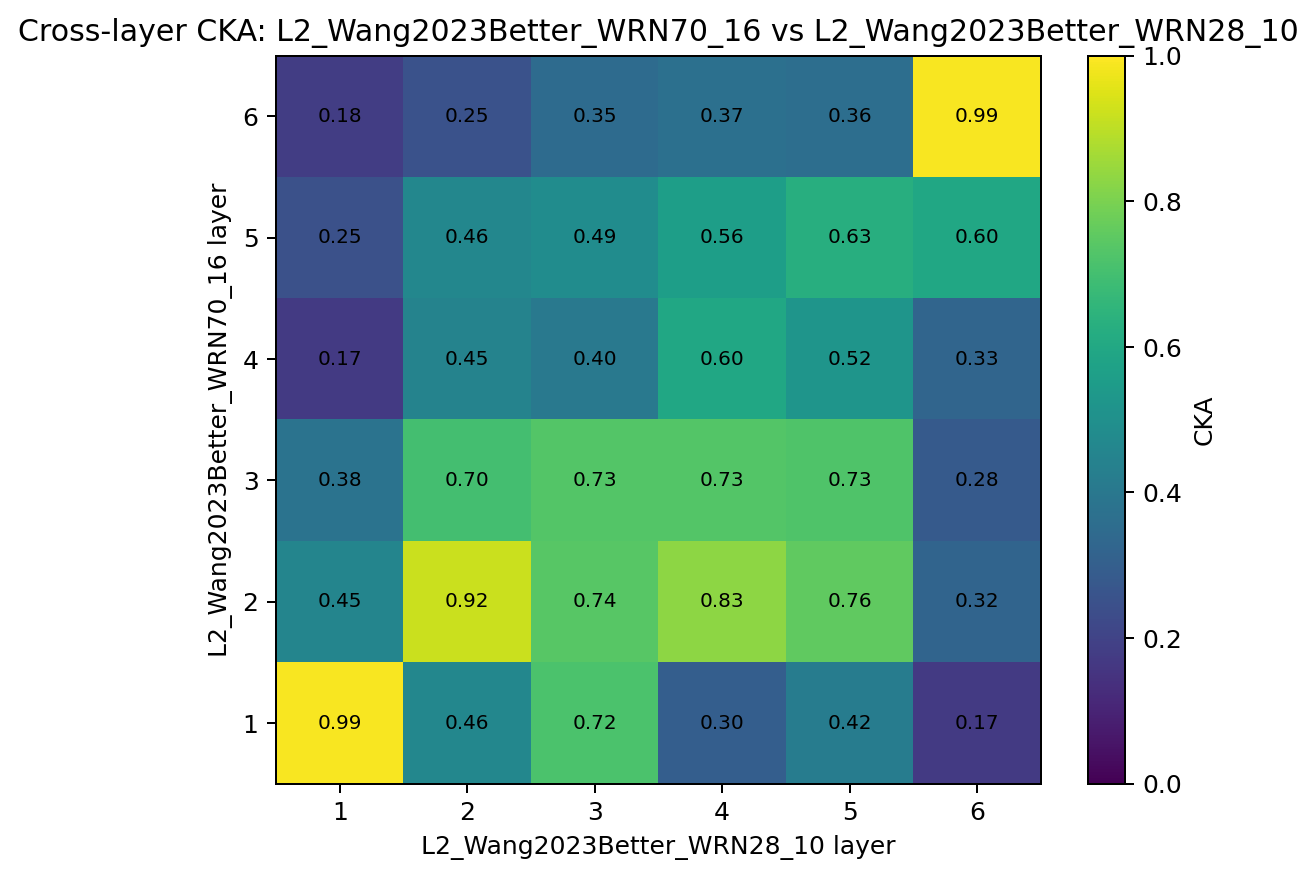}
        \caption{CIFAR-10, $\ell_2 = 0.5$, cross-layer}
        \label{fig:cifar10-l2-cross-layer-cka}
    \end{subfigure}
    \vspace{-0.25cm}
    \caption*{Models from Table~\ref{tab:cifar10_l2_models}.}
    \vspace{0.1cm}
    \hfill
    \begin{subfigure}[b]{0.48\columnwidth}
        \centering
        \includegraphics[width=\columnwidth]{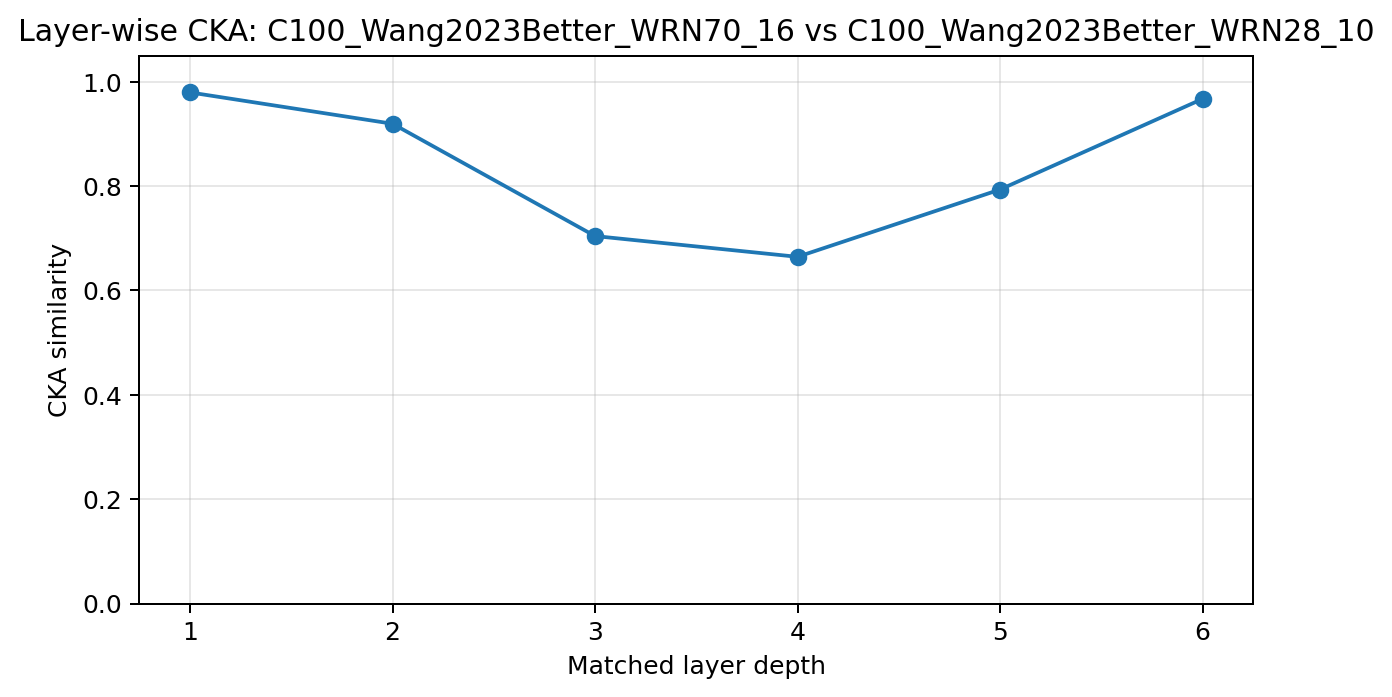}
        \caption{CIFAR-100, $\ell_\infty = 8/255$, layerwise}
        \label{fig:cifar100_layerwise_cka}
    \end{subfigure}
    \begin{subfigure}[b]{0.48\columnwidth}
        \centering
        \includegraphics[width=\columnwidth]{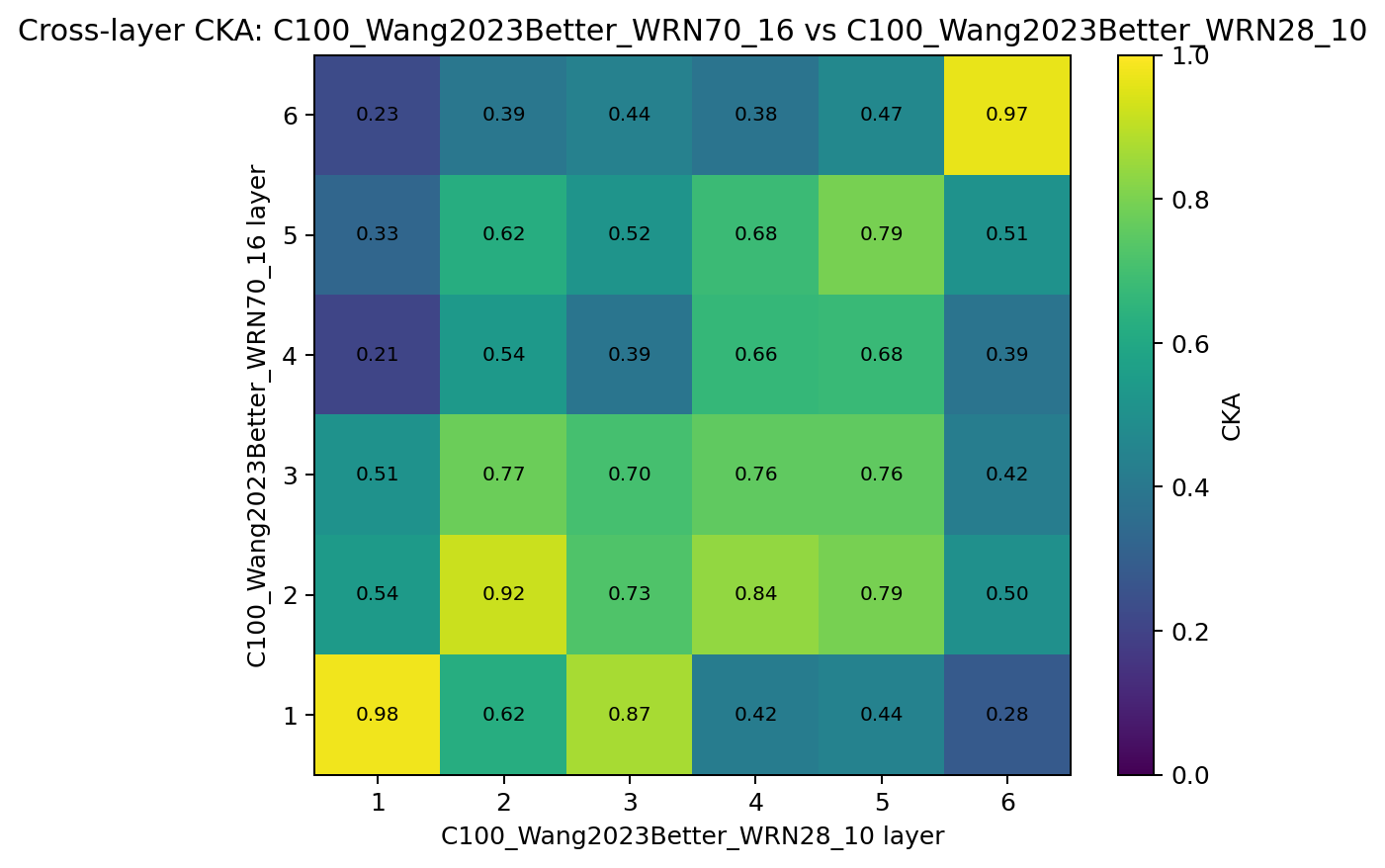}
        \caption{CIFAR-100, $\ell_\infty = 8/255$, cross-layer}
        \label{fig:cifar100_cross_layer_cka}
    \end{subfigure}
    \vspace{-0.25cm}
    \caption*{Models from Table~\ref{tab:cifar100_linf_models}.}
    \vspace{0.1cm}
    \hfill
    \centering
    \begin{subfigure}[b]{0.48\columnwidth}
        \centering
        \includegraphics[width=\columnwidth]{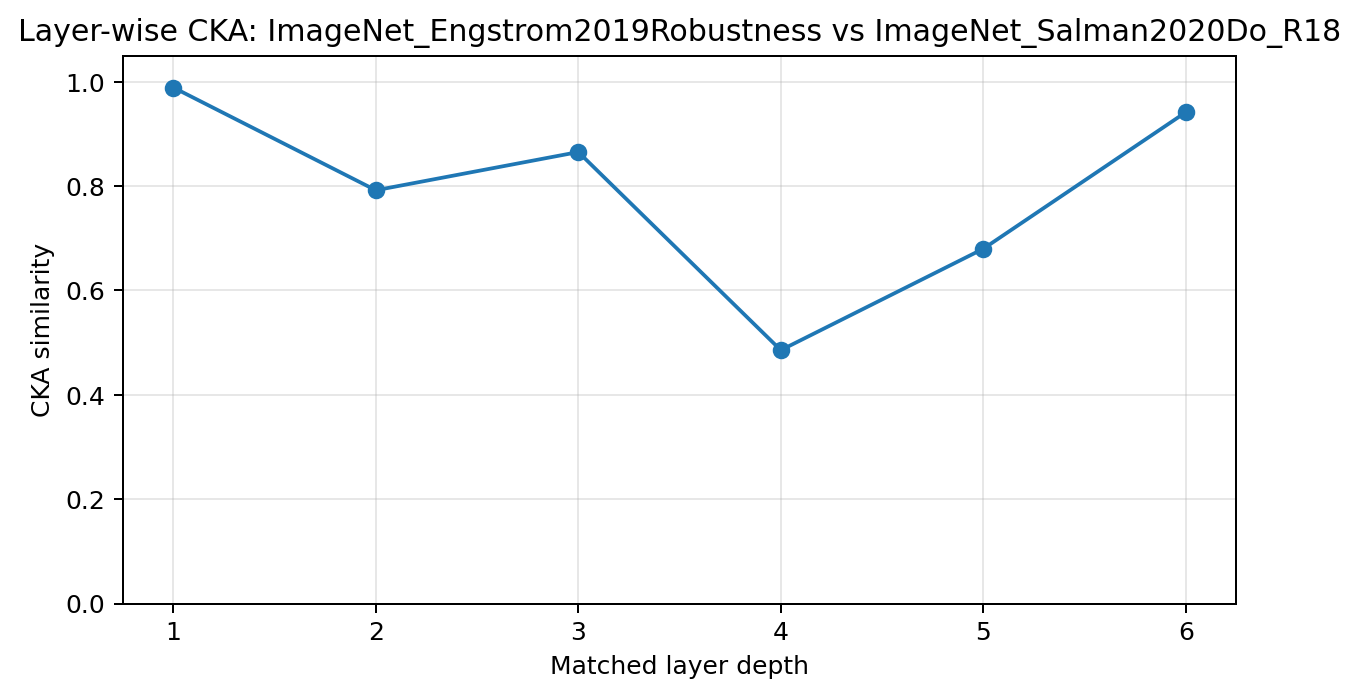}
        \caption{ImageNet, $\ell_\infty = 4/255$, layerwise}
        \label{fig:imagenet_layerwise_cka}
    \end{subfigure}
    \begin{subfigure}[b]{0.48\columnwidth}
        \centering
        \includegraphics[width=\columnwidth]{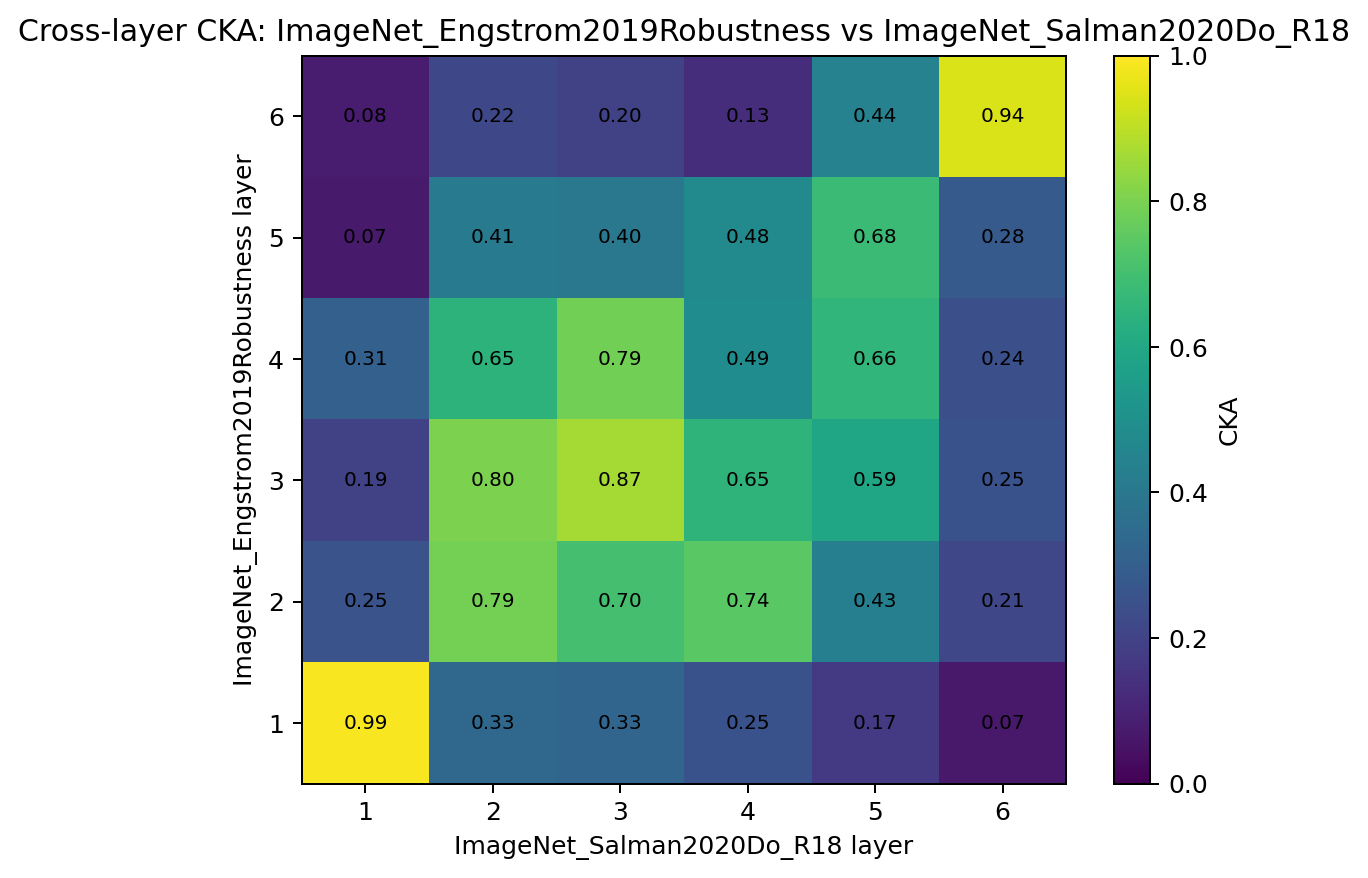}
        \caption{ImageNet, $\ell_\infty = 4/255$, cross-layer}
        \label{fig:imagenet_cross_layer_cka}
    \end{subfigure}
    \vspace{-0.25cm}
    \caption*{Models from Table~\ref{tab:imagenet_linf_models}.}
    \vspace{0.1cm}
    \hfill
    \caption{Pairwise layerwise (left) and cross-layer (right) CKA. Model details found in their tables.}
    \label{fig:cka-pairwise-analysis}
\end{figure}

Figure~\ref{fig:cifar10-l2-pairwise-cka} shows the pairwise layerwise CKA result for \textit{Wang2023Better\_WRN70\_16} and \textit{Wang2023Better\_WRN28\_10}. This pair was selected because it has the strongest SAT score and the clearest transferability relationship in the CIFAR-10 L2 benchmark.

The two Wang models show high similarity in the first and final selected layers, but lower similarity in the middle layers. This is important because the pair has strong attack-transfer similarity, but the representation similarity is not uniformly high across all layers. Therefore, strong SAT does not require every layer to be equally aligned. Instead, similarity at particular representation stages may be more relevant than uniform similarity throughout the whole network.

\subsubsection{CIFAR-100, \texorpdfstring{$\ell_\infty = 8/255$}{l-infinity = 8/255}}

Figure~\ref{fig:cifar100_layerwise_cka} shows the matched-layer CKA values for one CIFAR-100 model pair. The CKA values change across-layer depth, so the representation similarity is not constant across all selected layers. It shows the representation similarity diverging after the early layers and it recoverges at the later layers.

\subsubsection{ImageNet, \texorpdfstring{$\ell_\infty = 4/255$}{l-infinity = 4/255}}
The pairwise CKA example was selected from one of the highest-SAT ImageNet pairs. The selected pair is Engstrom ResNet-50 and Salman ResNet-18, which has the second-highest SAT score in the ImageNet, $\ell_\infty = 4/255$, benchmark. This pair is more informative than the highest-SAT pair because it combines strong attack-transfer similarity with a more varied layerwise CKA profile.

Figure~\ref{fig:imagenet_layerwise_cka} shows that this high-SAT pair does not have uniformly high matched-layer similarity. The first, third, and final selected layers show strong alignment, while the fourth selected layer drops clearly compared with the surrounding layers. This indicates that the strong attack-transfer similarity between the two models is not explained by uniform representation alignment across all matched layers. Instead, the relationship is concentrated in specific representation stages.

\subsection{Cross-layer Representation Alignment}

\subsubsection{CIFAR-10, \texorpdfstring{$\ell_2 = 0.5$}{l2 = 0.5}}
Figure~\ref{fig:cifar10-l2-cross-layer-cka} shows the cross-layer CKA result for the same Wang model pair. In this figure, every selected layer from one model is compared with every selected layer from the other model. This checks whether similar representations occur at shifted depths rather than only at matching layer positions.

\subsubsection{CIFAR-100, \texorpdfstring{$\ell_\infty = 8/255$}{l-infinity = 8/255}}

Figure~\ref{fig:cifar100_cross_layer_cka} shows the CKA values across all selected layer pairs for the same model pair. The highest values appear around similar or nearby layer positions, while other layer combinations have lower similarity. This gives a more detailed view than the matched-layer plot because it compares all selected layer combinations.

Overall, the CIFAR-100, $\ell_\infty = 8/255$, figures show that transferability, SAT, and CKA vary across model pairs and layer positions. The strongest SAT value is observed between the two Wang WideResNet models. The CKA figures show that representation similarity is not uniform across-layers.

\subsubsection{ImageNet, \texorpdfstring{$\ell_\infty = 4/255$}{l-infinity = 4/255}}
The cross-layer CKA analysis uses the same ImageNet model pair to examine whether the lower matched-layer similarity at layer 4 reflects a general loss of alignment or a shift in where the representations correspond across depth.

Figure~\ref{fig:imagenet_cross_layer_cka} shows that the weak matched-layer value around layer 4 does not mean that the models lose all representation alignment at this depth. Instead, Engstrom layer 4 aligns more strongly with neighbouring Salman layers than with the directly matched Salman layer 4. This suggests a shifted-depth alignment pattern, where similar representations appear at nearby but not always identical layer positions. Therefore, for this high-SAT pair, attack-transfer similarity appears together with selective and shifted representation alignment rather than uniform layer-by-layer similarity.

Overall, the ImageNet, $\ell_\infty = 4/255$, figures show that transferability, SAT, and CKA vary across model pairs and layer positions. The selected pairwise CKA example shows that high SAT can occur even when matched-layer CKA is uneven, and the cross-layer result suggests that some representation alignment may appear at shifted depths.







\section{Discussion}

\subsection{Depth-Dependence of the CKA-Transferability Relationship}

Across all three datasets, representation similarity, when analysed by the metrics we've discussed, does not relate to adversarial
transferability in a single, consistent way --- the relationship depends on both network
depth and dataset. In CIFAR-10 under $\ell_\infty$, CKA and transferability are positively
correlated at every layer except one: layer 4 produces a sharp inversion ($r=-0.804$),
where the pairs with the \emph{most} similar deep representations transfer \emph{least}.
The same inversion appears under the $\ell_2$ threat model ($\rho=-0.56$), with layer 5
swinging back to strongly positive ($\rho\approx0.71$), reinforcing that a single global
CKA score would mask this change in behaviour across depth. In the representative
Sehwag2021\_R18~$\rightarrow$~Wang2023\_WRN28 pair, a CKA of $0.7486$ co-occurs with a
saliency cosine similarity of only $0.5608$ and an entropy divergence of $1.13$, and the
CKA-saliency correlation at layer 4 ($r=-0.851$) closely tracks the CKA-transferability
correlation, adding assurance to our observation at layer 4. 
This suggests that at this depth, similarity in representations can decouple from our metrics that capture transferability behavior.

This depth-dependence, however, does not generalize uniformly. On CIFAR-100 and ImageNet,
the layer-wise and grouped CKA-transferability correlations are weak and inconsistent, with
no analog of the CIFAR-10 layer 4 inversion. The pairwise and cross-layer CKA results on
both datasets further show that representational correspondence between models can occur
at shifted rather than strictly matched depths --- most clearly in the ImageNet
Engstrom/Salman pair, where a weak matched-layer value at layer 4 reflects a shift
in \emph{where} the two models align rather than an outright loss of alignment.

\subsection{The Value of Directionality}

The directional transferability matrices show that transfer is not a symmetric property of
a model pair. In CIFAR-10 under $\ell_2$, \textit{Sehwag2021Proxy\_R18} receives strong
transfer from the WideResNet models (up to $0.73$) but produces very weak transfer in the
reverse direction (as low as $0.14$), behaving more like a transfer target than a transfer
source. This asymmetry recurs across benchmarks: in CIFAR-100 and ImageNet, transfer values
are consistently non-uniform across the matrix, with some source models transferring far
more strongly to specific targets than others. An undirected, pairwise summary such as SAT
collapses this asymmetry into a single bidirectional score, and while this
makes SAT effective at flagging strongly related pairs, such as the two Wang WideResNet
variants across all three datasets, it cannot on its own reveal which model in a pair is
driving the relationship. 

\subsection{Combining Representational and Behavioral Metrics}

CKA on its own provides a single number describing how similar two models' representations
are at a given layer, but it offers no account of what that similarity implies for
adversarial behaviour, or whether it implies the same thing in both directions. The
transferability matrix and SAT fill this gap by attaching a behavioral outcome to each
representational similarity score, turning an otherwise abstract measure of representation similarity into something that can be checked against how models actually fail together. In
doing so, they frequently reveal that a single CKA value can correspond to very different
real-world outcomes depending on which model is attacking which, information that the CKA
score by itself has no way to express.

The clearest example is \textit{Sehwag2021Proxy\_R18} in the CIFAR-10 $\ell_2$ benchmark.
CKA reports how similarly the models are structurally, but with the transferability matrix we can see examples crafted on the WideResNet models transfer strongly to \textit{Sehwag\_R18} (up to $0.73$), while examples
crafted on \textit{Sehwag\_R18} transfer only weakly back (as low as $0.14$). This shows that
the representational overlap CKA detects between this pair does not translate into an
equally shared vulnerability in both directions; \textit{Sehwag\_R18}'s decision boundary can
be crossed by adversarial examples found on the WideResNet models,
but not the reverse. Without the transferability matrix, this distinction would be invisible. 

SAT adds a second, complementary kind of value: it identifies which pairs are worth
representational scrutiny in the first place, independent of what CKA reports. In both
CIFAR-10 and CIFAR-100, the two Wang WideResNet variants have the highest SAT score in
their respective benchmarks, flagging them as the most behaviorally related pair before any
layer-wise analysis is performed. The behavioral flagging becomes insightful when comparing it to the CKA results: their matched-layer CKA is high near the input and output but dips in the middle layers. Which becomes meaningful in light of the fact that SAT has already established these two models as strongly linked behaviorally. The same logic applies in ImageNet, where the Engstrom ResNet-50 and Salman ResNet-18 pair was deliberately chosen for its high SAT score precisely because it combines strong behavioral similarity with a varied CKA profile, making it a more informative example than the single highest-SAT pair, whose CKA profile would have offered less to explain.

\section{Conclusion}

This paper used adversarial transferability as a lens for probing layerwise
representation similarity on robust models, combining CKA, transferability, and SAT across CIFAR-10 ($\ell_\infty$ and
$\ell_2$), CIFAR-100, and ImageNet. The results show that the relationship between
representational similarity and transferability is layer-dependent rather than
uniform: CIFAR-10 exhibits a clear positive relationship at most layers that inverts
sharply at layer 4, while this pattern weakens substantially on CIFAR-100 and
ImageNet, indicating that such effects are benchmark-dependent and should not be
assumed to generalize without direct verification. The pairwise and cross-layer CKA
results further show that strong bidirectional attack-transfer similarity does not
require uniform layer-by-layer alignment, and that representational correspondence
can appear at shifted as well as matched depths, limiting the completeness of
matched-layer comparison alone.

Taken together, these findings support our central methodological argument: no
single metric fully characterizes the relationship between representation and
adversarial behavior. CKA, SAT, and our directional transferability matrix offer complementary representational and
behavioral perspectives whose combination reveals structure, such as the layer 4
anomaly, that neither surfaces in isolation. This demonstrates that adversarial
transferability can serve as a useful diagnostic tool for representation analysis,
while cautioning against treating similarity metrics as universal predictors of
model behavior across datasets and architectures. Future work extending this
analysis to a broader, more architecturally diverse set of models --- particularly
non-robust models --- would help establish how general these layer-dependent
effects truly are.

\subsubsection{Acknowledgements}
The authors thank  Mohammed Alkhodari, Nandakishan Jinu, Thanasis Moutsianas and Jesse Lemeer, who contributed to the early stages of this work as part of the Master Research Group project at the Department of Advanced Computing Sciences (DACS) in Maastricht University.
This work was partially funded by the ITEA / EUREKA Cluster project PHRESH (Patient Health Response in Emergent and Secure Habitats for Connected Healthcare, project no.\ 23010).

\bibliographystyle{IEEEtran}
\bibliography{references}

\newpage\appendix

\section{CKA Definition}
\label{app:CKA}

CKA was used to measure the similarity between internal representations of the selected models. The purpose of this analysis was not only to observe whether models learn similar features, but also to test whether representation similarity is related to attack-transfer behaviour. 

After the adversarial examples and transferability results were computed, intermediate features were extracted from each model using a fixed set of selected layers. To keep the comparison manageable and consistent across models, a maximum of six representative layers was used.

For two layers, let $X \in \mathbb{R}^{n \times d_x}$ and $Y \in \mathbb{R}^{n \times d_y}$ represent the extracted activations from two models over the same $n$ input examples. Linear CKA was then computed as a normalized similarity score between the two representation matrices:
\[
\mathrm{CKA}(X,Y) =
\frac{|X^\top Y|_F^2}
{|X^\top X|_F |Y^\top Y|_F}.
\]
A higher CKA value means that the two layers have more similar representations, while a lower value means that their representations are less aligned.

Two types of CKA analysis were computed. First, layer-wise CKA compared matching layer positions between two models, such as layer 1 with layer 1 and layer 2 with layer 2. This gives a direct view of how representation similarity changes across model depth. Second, cross-layer CKA compared every selected layer from one model with every selected layer from the other model. This was used to check whether similar representations appear at shifted depths, which can happen when models have different architectures or training strategies.

After computing CKA, the layer-wise scores were grouped into early, middle, and late layer groups. These group-level CKA scores were then compared with  transferability values to test whether higher representation similarity is associated with stronger source-to-target attack transfer. In addition, individual layer correlations were calculated to examine whether specific layers have stronger local relationships with transferability.

\clearpage

\section{Models}
\label{app:models}


\begin{table}[h!]
\centering
\scriptsize
\setlength{\tabcolsep}{4pt}
\renewcommand{\arraystretch}{1.15}
\caption{Models selected for CIFAR-10, $\ell_\infty$, $\varepsilon = 8/255$.}
\label{tab:cifar10_linf_models}

\begin{tabularx}{\textwidth}{@{}c
>{\ttfamily\raggedright\arraybackslash}X
c
c
>{\raggedright\arraybackslash}X@{}}
\toprule
\textbf{Rank} & \textbf{Model ID} & \textbf{Arch.} & \textbf{RA (\%)} & \textbf{Motivation} \\
\midrule
5  & \seqsplit{Wang2023Better\_WRN-70-16} & WRN-70-16 & 70.69 & Top 5; high depth and higher width. \\
10 & \seqsplit{Wang2023Better\_WRN-28-10} & WRN-28-10 & 67.31 & Same training as rank 5, but lower depth and lower width. \\
11 & \seqsplit{Rebuffi2021Fixing\_70\_16\_cutmix\_extra} & WRN-70-16 & 66.56 & Same architecture as rank 5, but different training. \\
19 & \seqsplit{Gowal2021Improving\_28\_10\_ddpm\_100m} & WRN-28-10 & 63.38 & Same architecture as rank 10, but different training. \\
21 & \seqsplit{Rade2021Helper\_extra} & WRN-34-10 & 62.83 & Intermediate depth with the same width. \\
59 & \seqsplit{Sehwag2021Proxy\_R18} & ResNet-18 & 55.54 & Best ResNet model in this group; different architecture from WRN and lower RA. \\
\bottomrule
\end{tabularx}

\end{table}


\begin{table}[htbp]
\centering
\scriptsize
\setlength{\tabcolsep}{4pt}
\renewcommand{\arraystretch}{1.15}

\caption{Models selected for CIFAR-10, $\ell_2$, $\varepsilon = 0.5$.}
\label{tab:cifar10_l2_models}

\begin{tabularx}{\textwidth}{@{}c
>{\ttfamily\raggedright\arraybackslash}X
c
c
>{\raggedright\arraybackslash}X@{}}
\toprule
\textbf{Rank} & \textbf{Model ID} & \textbf{Arch.} & \textbf{RA (\%)} & \textbf{Motivation} \\
\midrule
1  & \seqsplit{Wang2023Better\_WRN-70-16} & WRN-70-16 & 84.97 & Best model in this group; same model family as rank 5 for $\ell_\infty$. \\
3  & \seqsplit{Wang2023Better\_WRN-28-10} & WRN-28-10 & 83.68 & Same model family as rank 10 for $\ell_\infty$. \\
4  & \seqsplit{Rebuffi2021Fixing\_70\_16\_cutmix\_extra} & WRN-70-16 & 82.32 & Same architecture as one of the selected $\ell_\infty$ models. \\
14 & \seqsplit{Sehwag2021Proxy\_R18} & ResNet-18 & 74.41 & Best ResNet model in this group; same model family as rank 59 for $\ell_\infty$. \\
\bottomrule
\end{tabularx}

\end{table}


\begin{table}[htbp]
\centering
\scriptsize
\setlength{\tabcolsep}{4pt}
\renewcommand{\arraystretch}{1.15}

\caption{Models selected for CIFAR-100, $\ell_\infty$, $\varepsilon = 8/255$.}
\label{tab:cifar100_linf_models}

\begin{tabularx}{\textwidth}{@{}c
>{\ttfamily\raggedright\arraybackslash}X
c
c
>{\raggedright\arraybackslash}X@{}}
\toprule
\textbf{Rank} & \textbf{Model ID} & \textbf{Arch.} & \textbf{RA (\%)} & \textbf{Motivation} \\
\midrule
1  & \seqsplit{Wang2023Better\_WRN-70-16} & WRN-70-16 & 42.67 & Best model in this group; same architecture family as the selected CIFAR-10 model. \\
5  & \seqsplit{Wang2023Better\_WRN-28-10} & WRN-28-10 & 38.77 & Same architecture family as rank 10 for CIFAR-10. \\
15 & \seqsplit{Rebuffi2021Fixing\_70\_16\_cutmix\_ddpm} & WRN-70-16 & 32.06 & Similar architecture to the selected CIFAR-10 model, but trained with DDPM synthetic data. \\
33 & \seqsplit{Addepalli2022Efficient\_RN18} & ResNet-18 & 27.67 & Best ResNet model in this group; different architecture from WRN. \\
\bottomrule
\end{tabularx}

\end{table}


\begin{table*}[h]
\centering
\scriptsize
\setlength{\tabcolsep}{4pt}
\renewcommand{\arraystretch}{1.15}

\caption{Models selected for ImageNet, $\ell_\infty$, $\varepsilon = 4/255$.}
\label{tab:imagenet_linf_models}

\begin{tabularx}{\textwidth}{@{}c
>{\ttfamily\raggedright\arraybackslash}X
c
c
>{\raggedright\arraybackslash}X@{}}
\toprule
\textbf{Rank} & \textbf{Model ID} & \textbf{Arch.} & \textbf{RA (\%)} & \textbf{Motivation} \\
\midrule
24 & \seqsplit{Salman2020Do\_50\_2} & WRN-50-2 & 38.14 & Similar rank to ResNet-50, but with a WRN architecture. \\
25 & \seqsplit{Salman2020Do\_R50} & ResNet-50 & 34.96 & Best ResNet-50 model in this group. \\
27 & \seqsplit{Engstrom2019Robustness} & ResNet-50 & 29.22 & Same architecture as rank 25, but trained differently. \\
29 & \seqsplit{Salman2020Do\_R18} & ResNet-18 & 25.32 & Best ResNet-18 model in this group; shallower than ResNet-50. \\
\bottomrule
\end{tabularx}
\end{table*}

\section{Experiment Diagrams}
\subsection{Transfer by Layer Group, CIFAR-10, $\ell_2 = 0.5$}
\begin{figure}[H]
        \centering
        \includegraphics[width=0.6\textwidth]{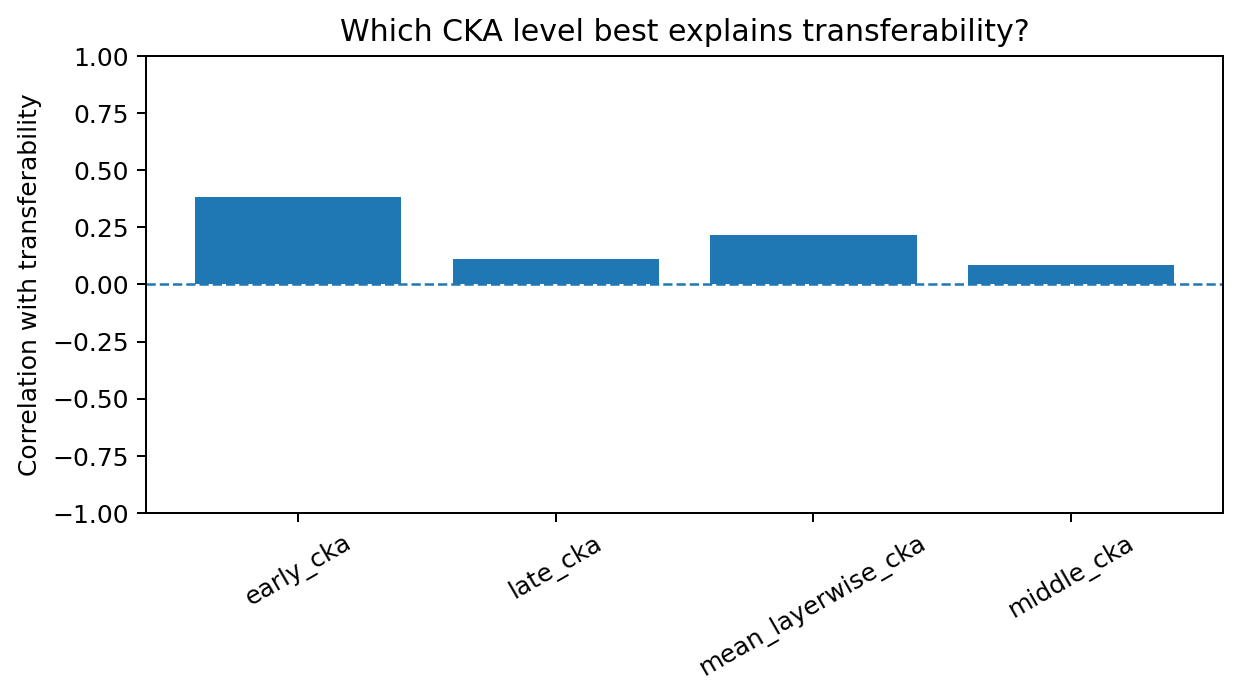}
        \caption{CKA-transfer by layer group.}
        \label{fig:cifar10-l2-group-corr}
        \caption{Layer and layer group correlation profiles CIFAR-10, $\ell_2 = 0.5$. Models from Table \ref{tab:cifar10_l2_models}.}
        \label{fig:cifar10-l2-layer-profile-group}
\end{figure}

\subsection{Transfer by Layer Group, CIFAR-100, $\ell_\infty = 8/255$}
\begin{figure}[H]
    \centering
    \includegraphics[width=0.75\textwidth]{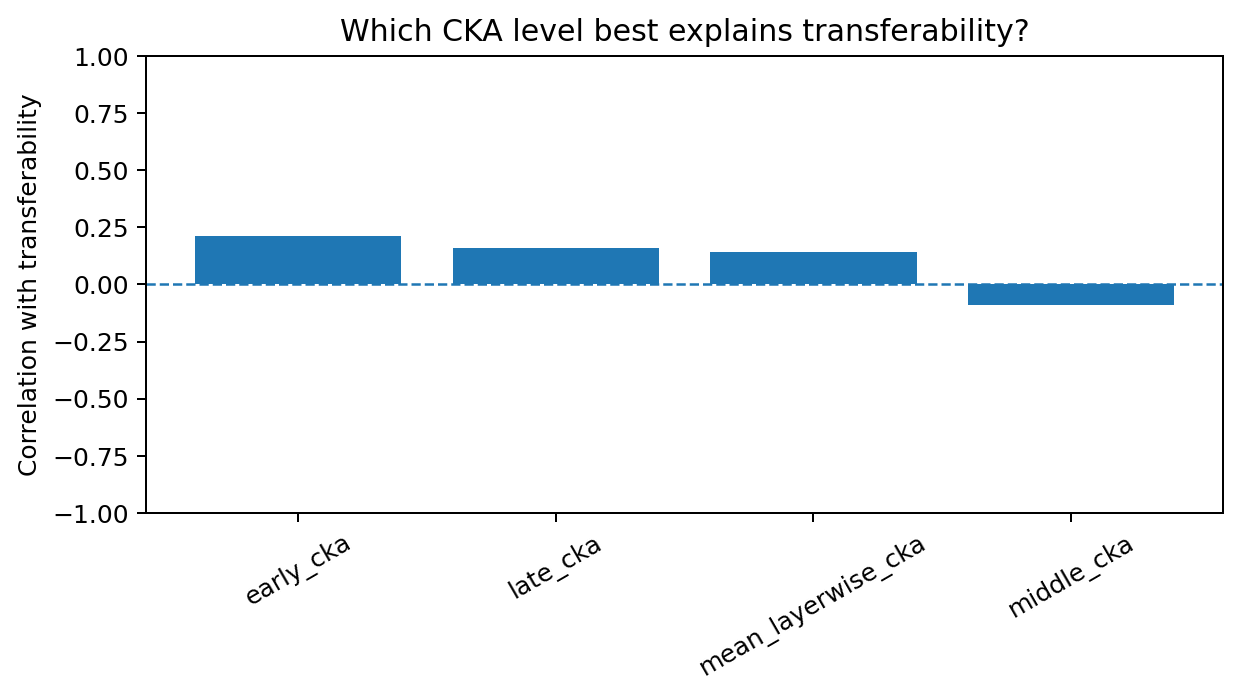}
    \caption{CKA-transfer by layer group.}
    \label{fig:cifar100_cka_group_correlations}
    \caption{Layer and layer group correlation profiles CIFAR-100, $\ell_\infty = 8/255$. Models from Table \ref{tab:cifar100_linf_models}.}
    \label{fig:cifar100-layer-profile-group}
\end{figure}

\subsection{Transfer by Layer Group, ImageNet, $\ell_\infty = 4/255$}
\begin{figure}[H]
    \centering
    \includegraphics[width=0.75\textwidth]{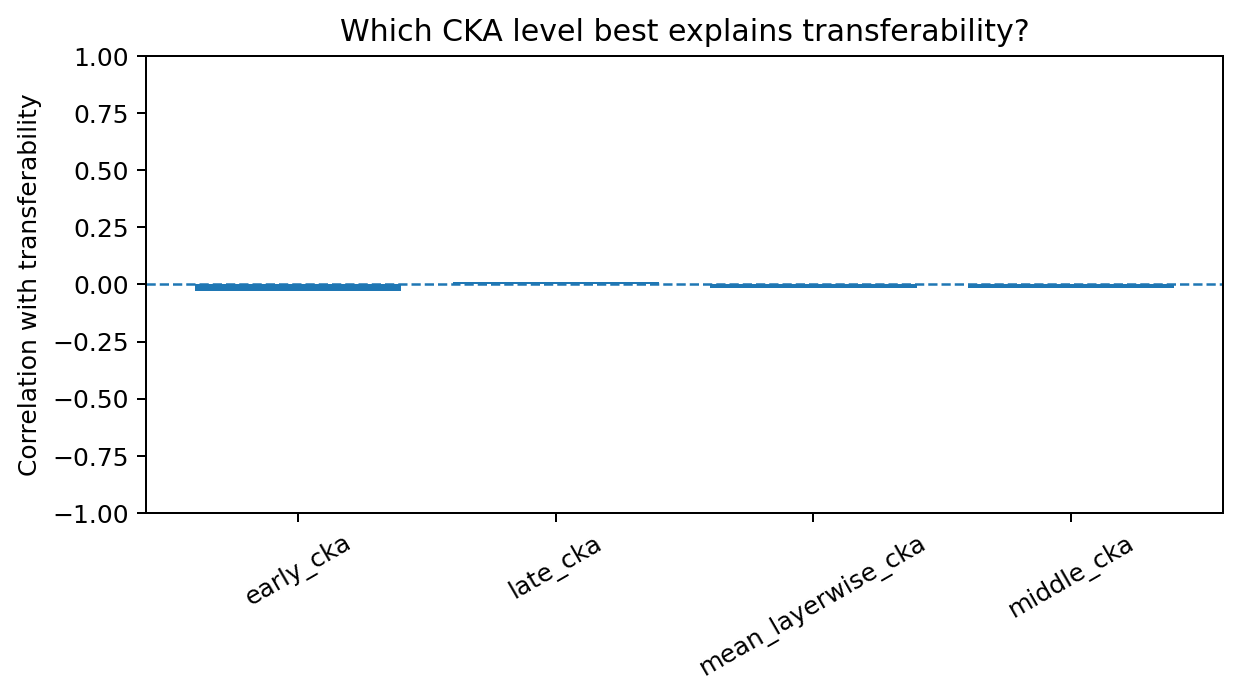}
    \caption{CKA-transfer by layer group.}
    \label{fig:imagenet_cka_group_correlations}
    \caption{Layer and layer group correlation profiles ImageNet, $\ell_\infty = 4/255$. Models from Table \ref{tab:imagenet_linf_models}.}
    \label{fig:imagenet-layer-profile-group}
\end{figure}

\clearpage

\section{Generative AI Usage Disclosure}
Generative AI tools (ChatGPT, Claude, Gemini and DeepSeek) were used to polish language and restructure author-written text, and to assist in implementing and debugging the experimental and analysis code. They were not used to produce empirical results, data, or citations, and the authors take full responsibility for all content.

\section{Analysis Pipeline}
\label{sec:Representation Analysis pipeline}
\begin{figure}[h]
    \centering
    \includegraphics[width=\columnwidth]{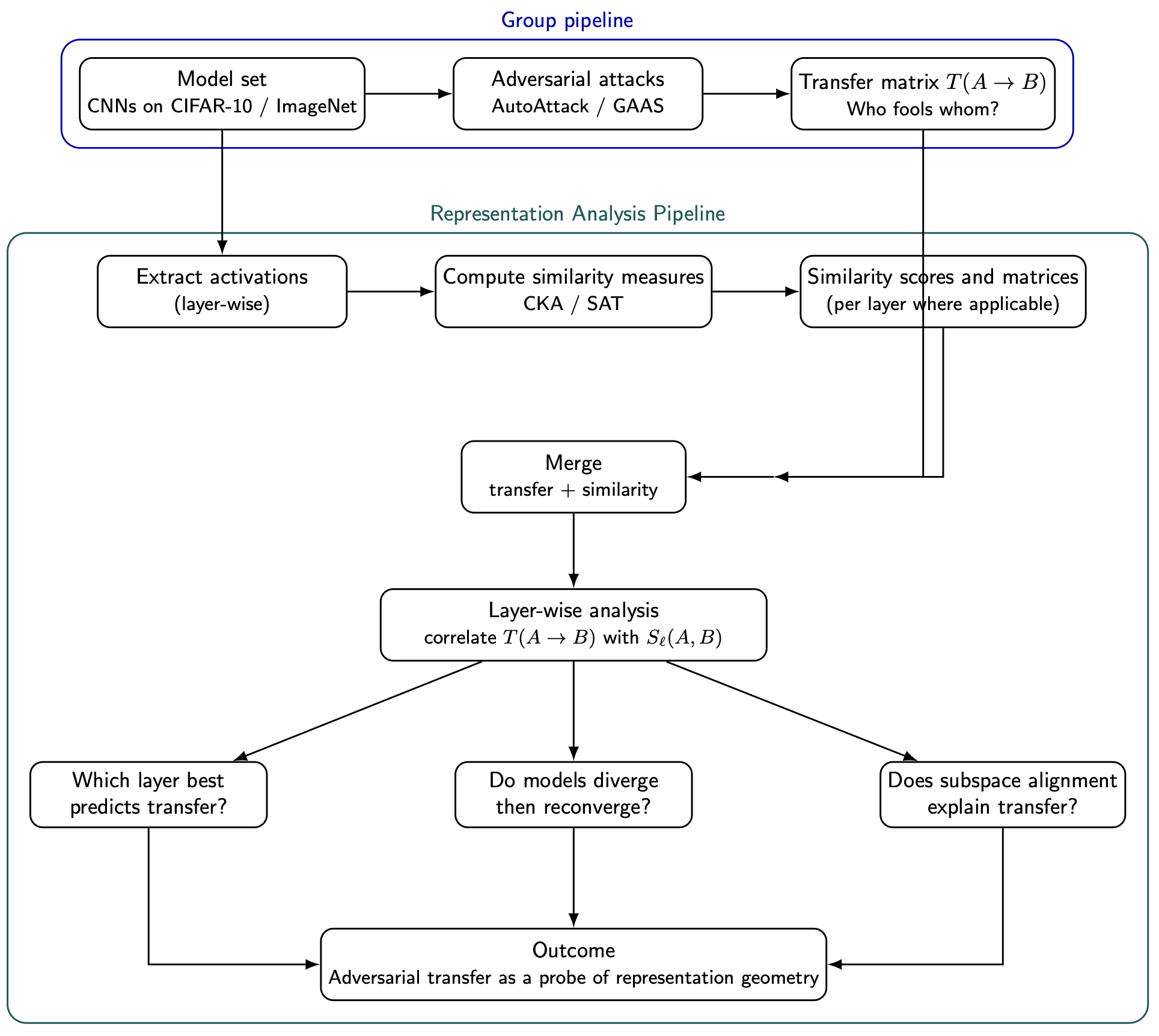}
    \caption{A flowchart showing the group pipeline and the representation-analysis pipeline.}
    \label{fig:methodology_flowchart}
\end{figure}
\clearpage

\section{GradCAM examples}
\label{app:appendix_gradcam}

\begin{figure}[h]
    \centering
    \includegraphics[width=0.75\columnwidth]{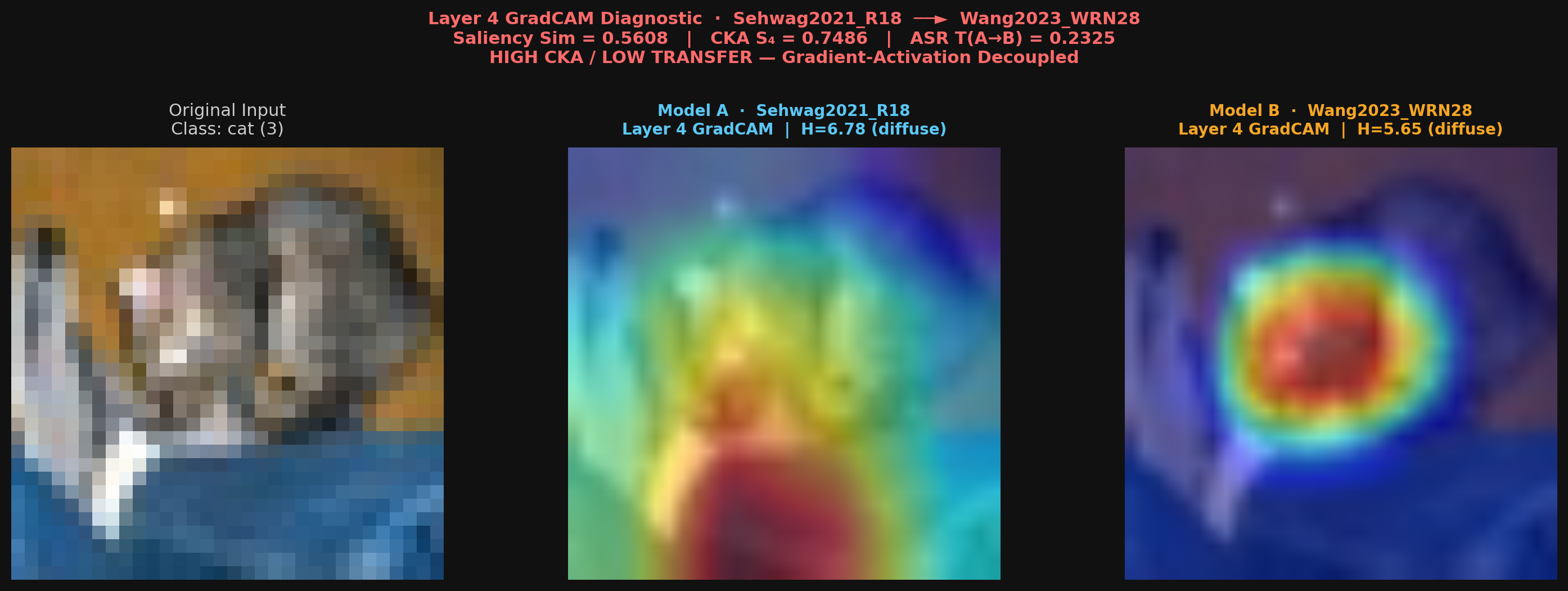}
    \caption{GradCAM layer4 demo: Sehwag2021\_R18 $\rightarrow$ Wang2023\_WRN28}
    \label{fig:gradcam-demo1}
\end{figure}

\begin{figure}[h]
    \centering
    \includegraphics[width=0.32\columnwidth]{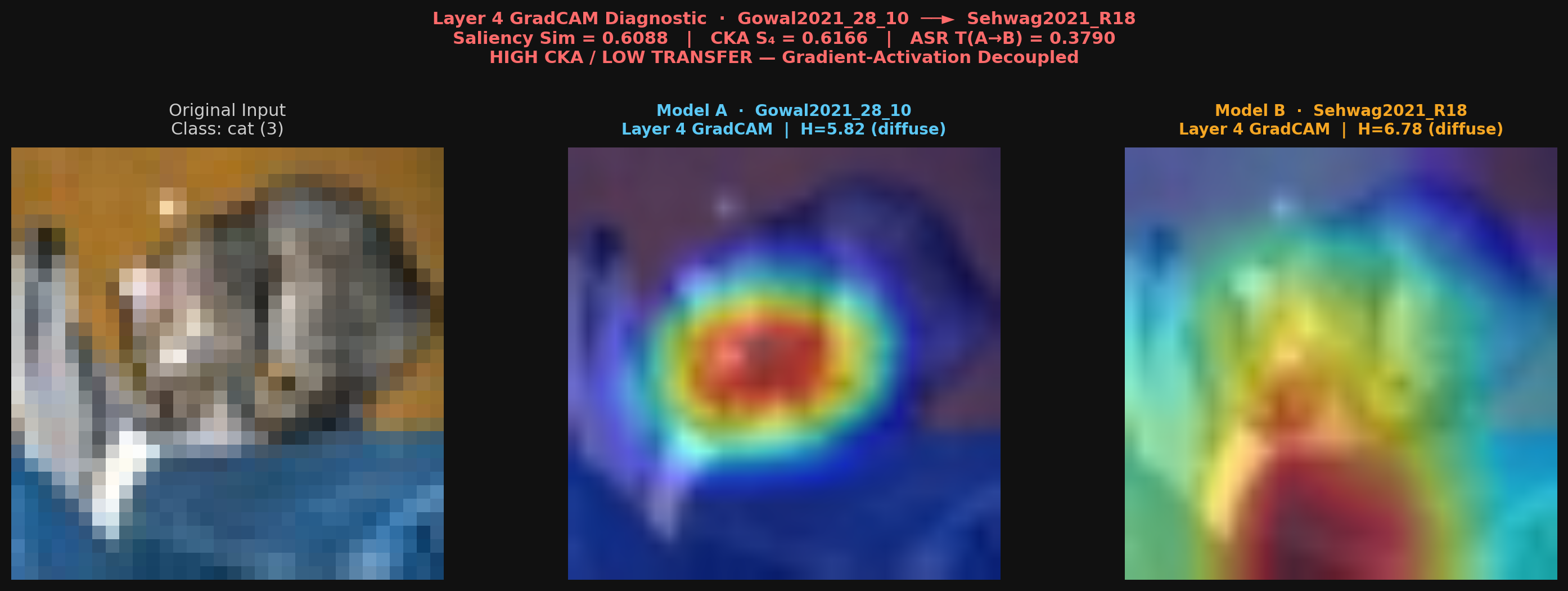}
    \includegraphics[width=0.32\columnwidth]{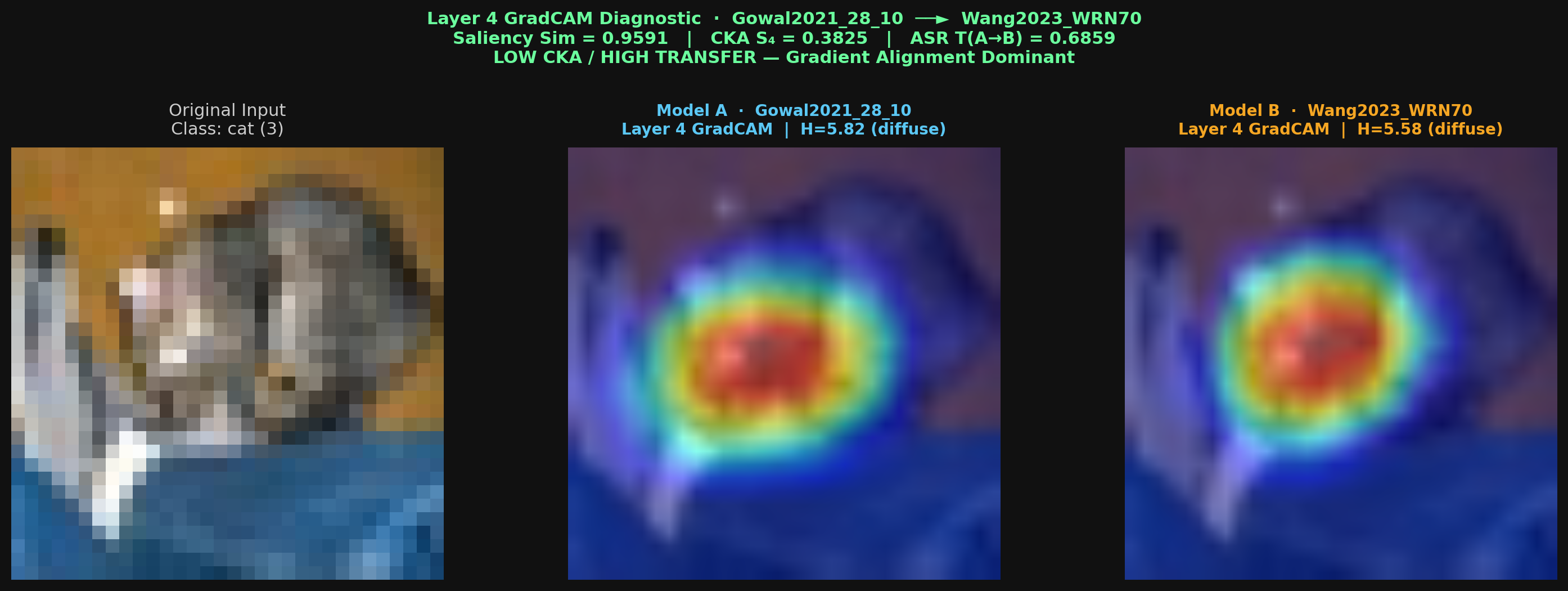}
    \includegraphics[width=0.32\columnwidth]{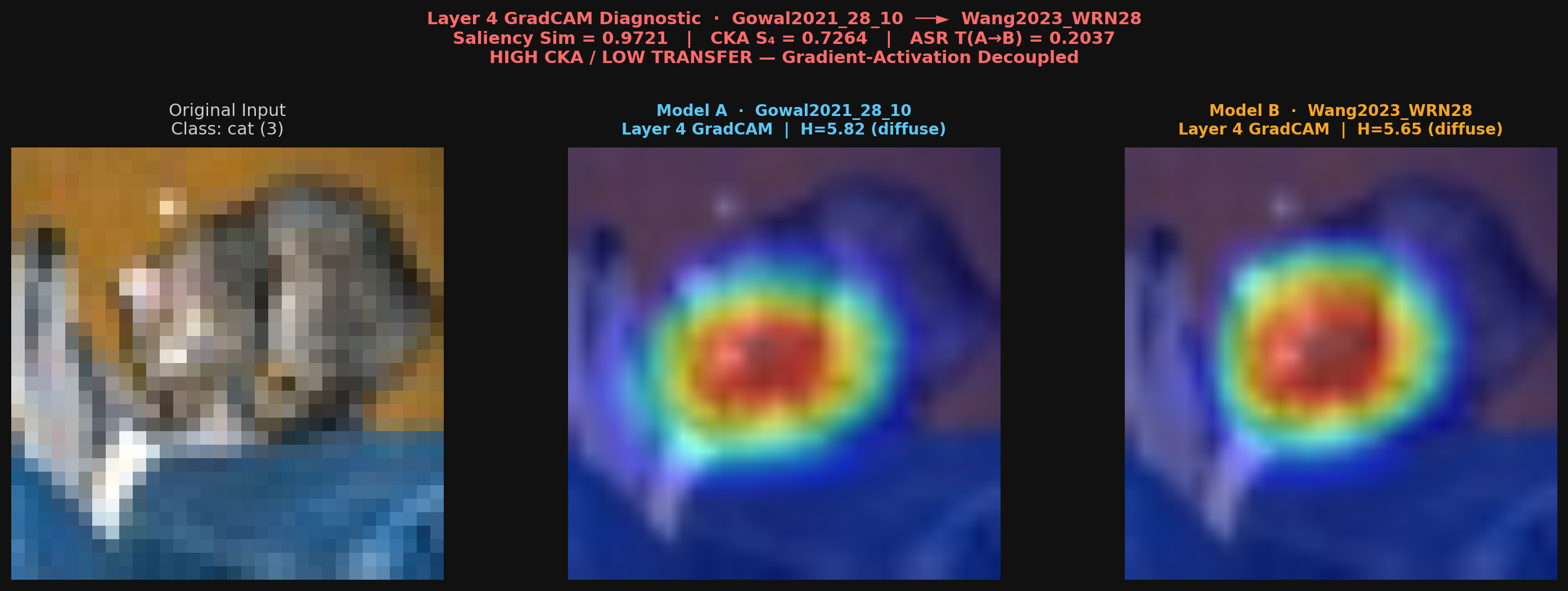}
    
    \includegraphics[width=0.32\columnwidth]{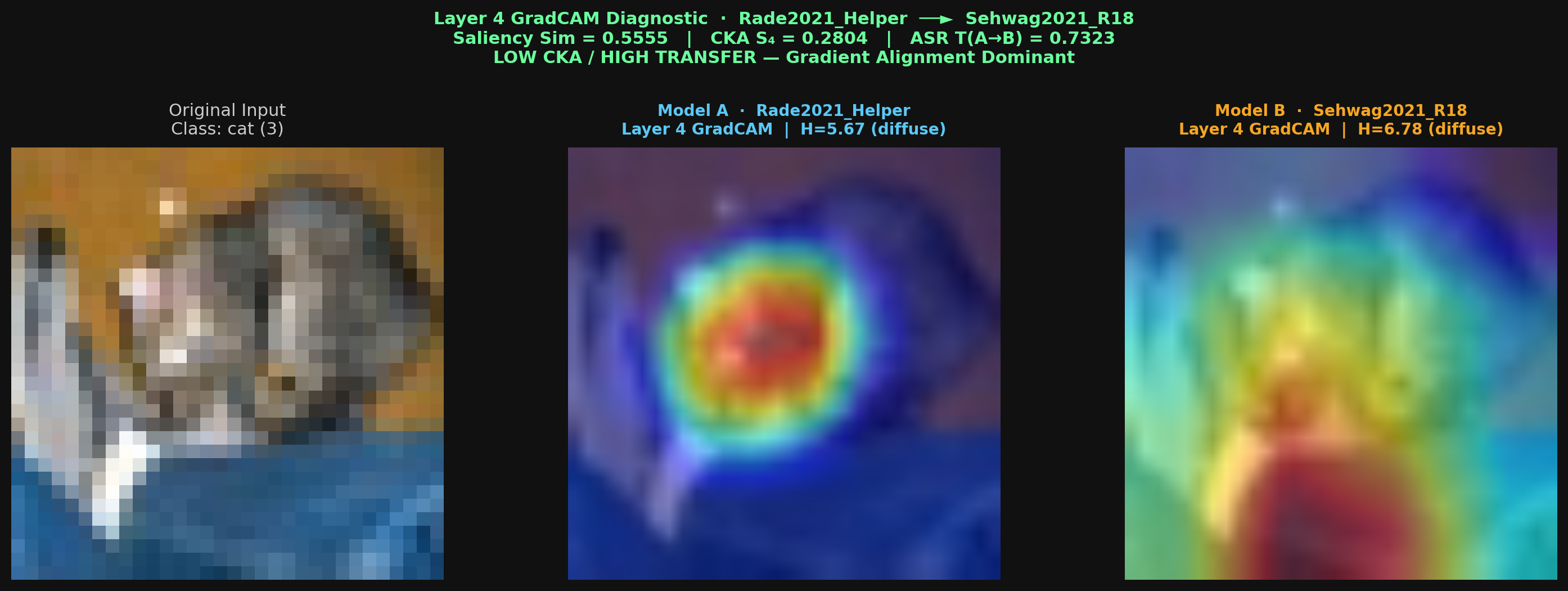}
    \includegraphics[width=0.32\columnwidth]{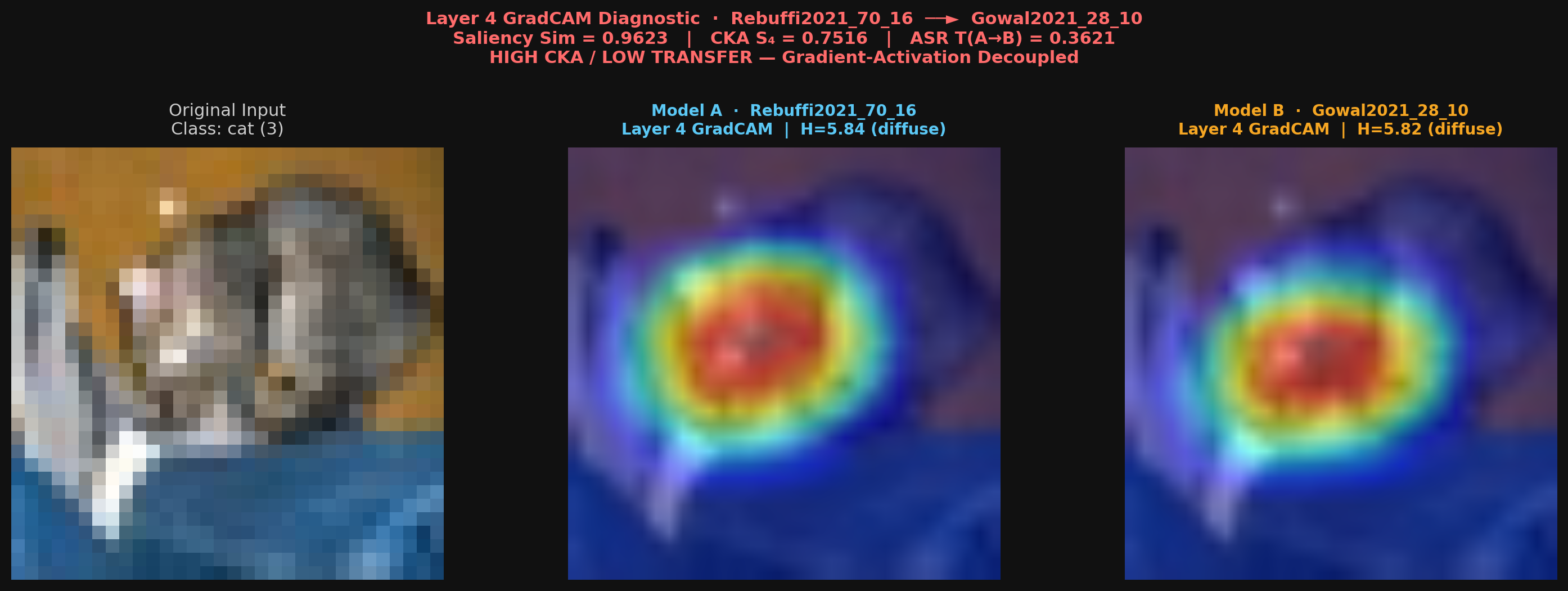}
    \includegraphics[width=0.32\columnwidth]{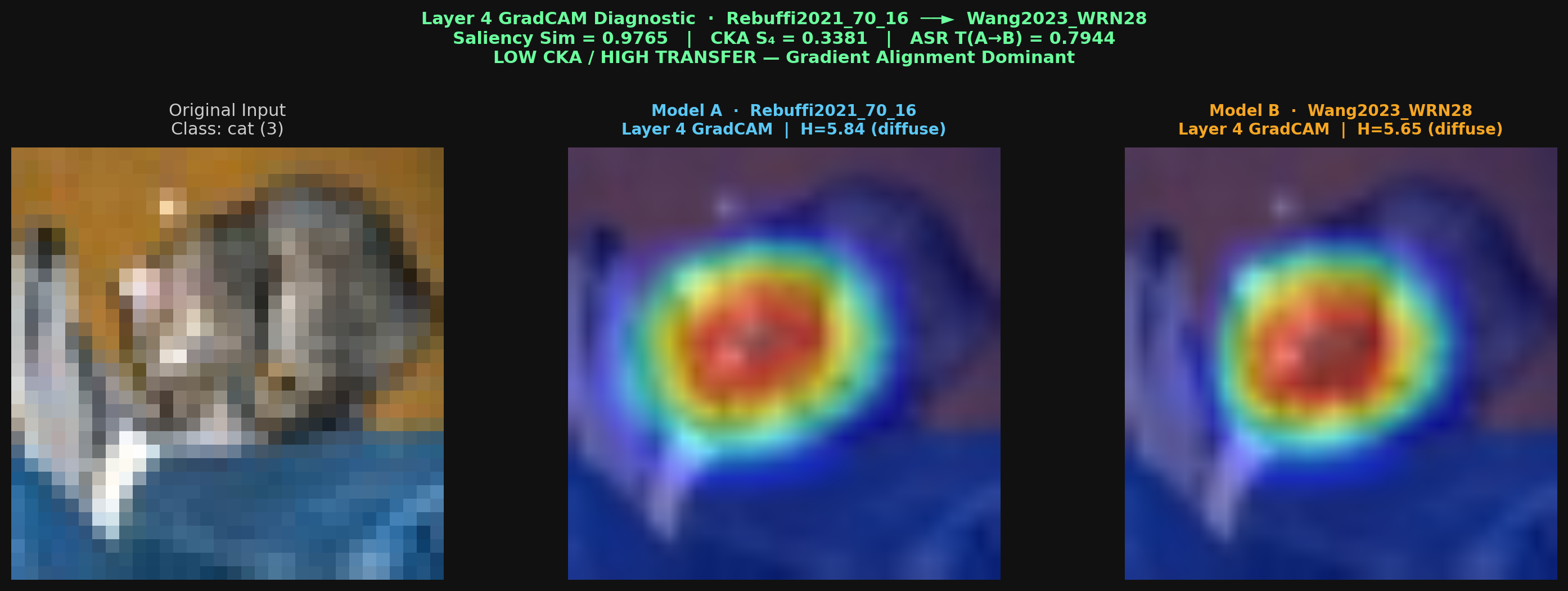}
    
    \includegraphics[width=0.32\columnwidth]{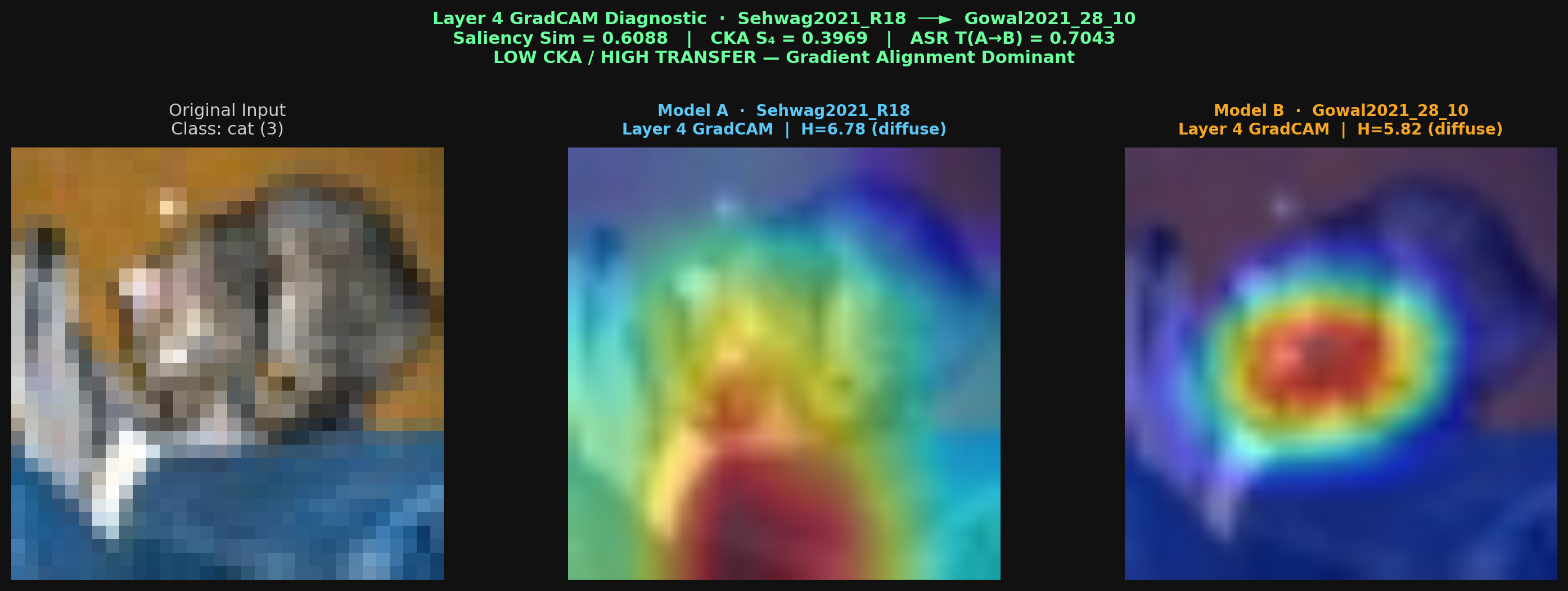}
    \includegraphics[width=0.32\columnwidth]{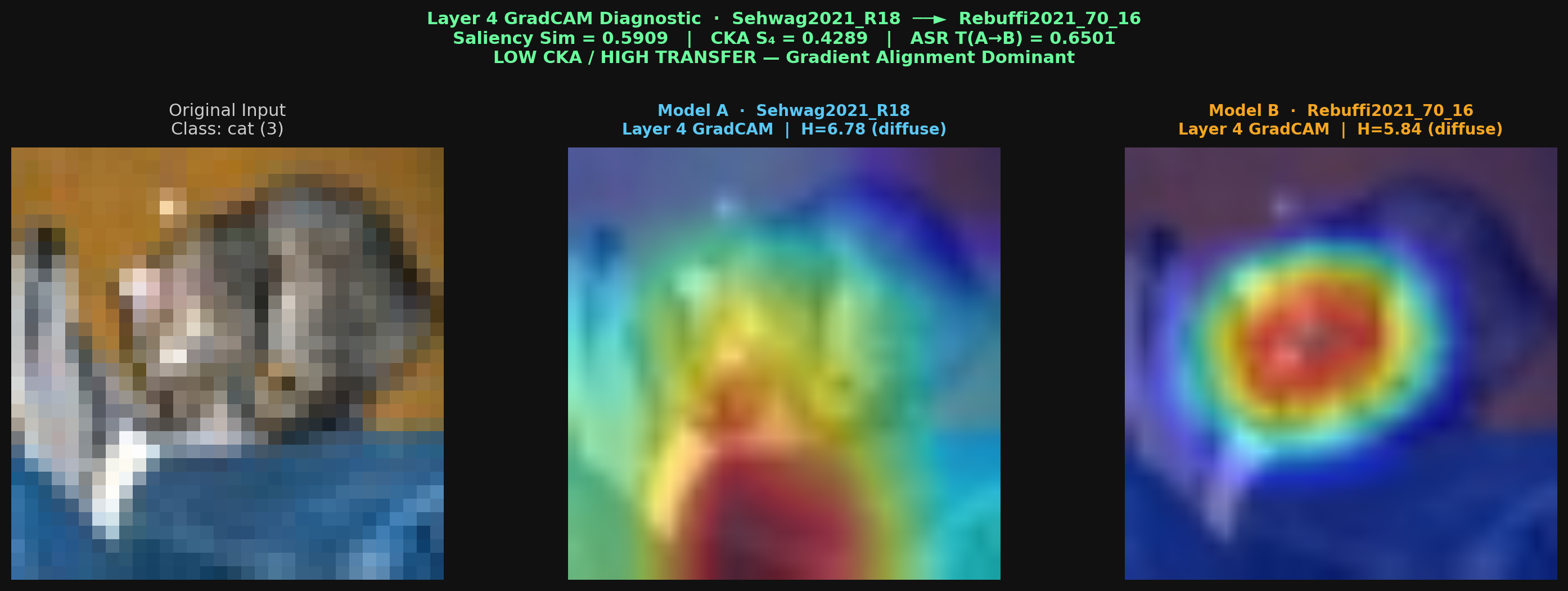}
    \includegraphics[width=0.32\columnwidth]{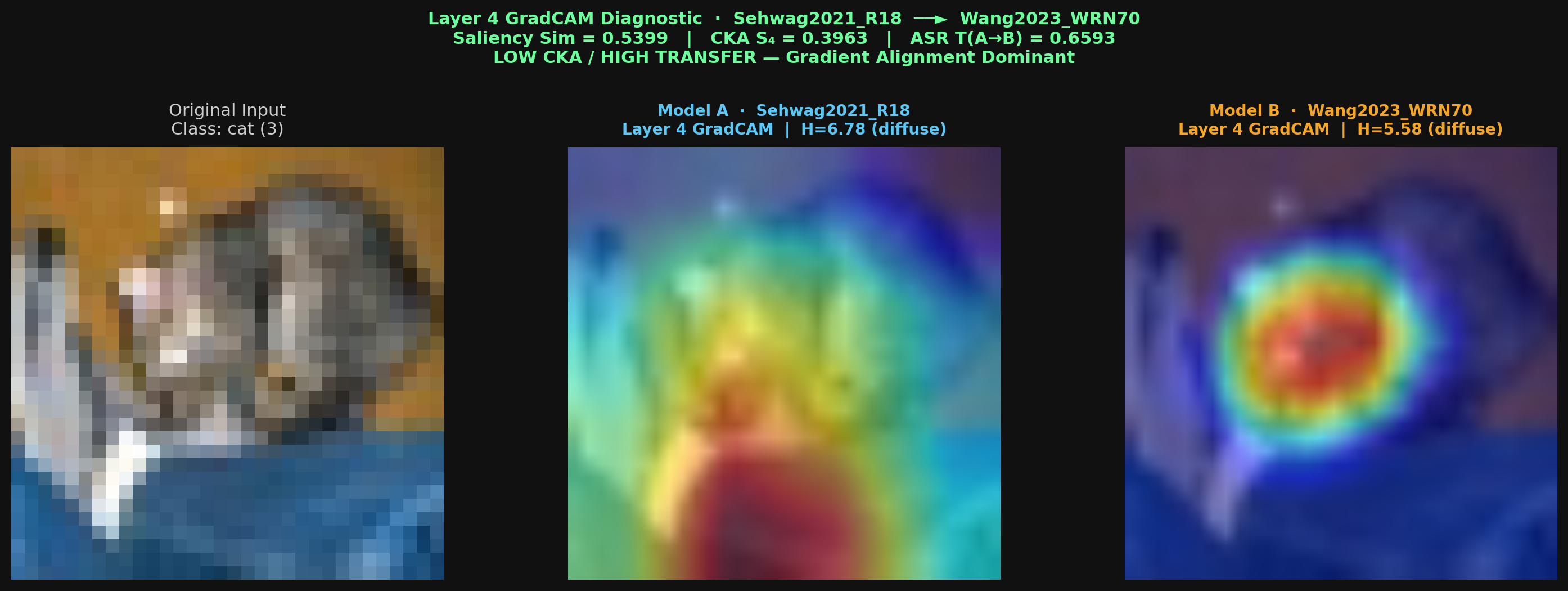}
    
    \includegraphics[width=0.32\columnwidth]{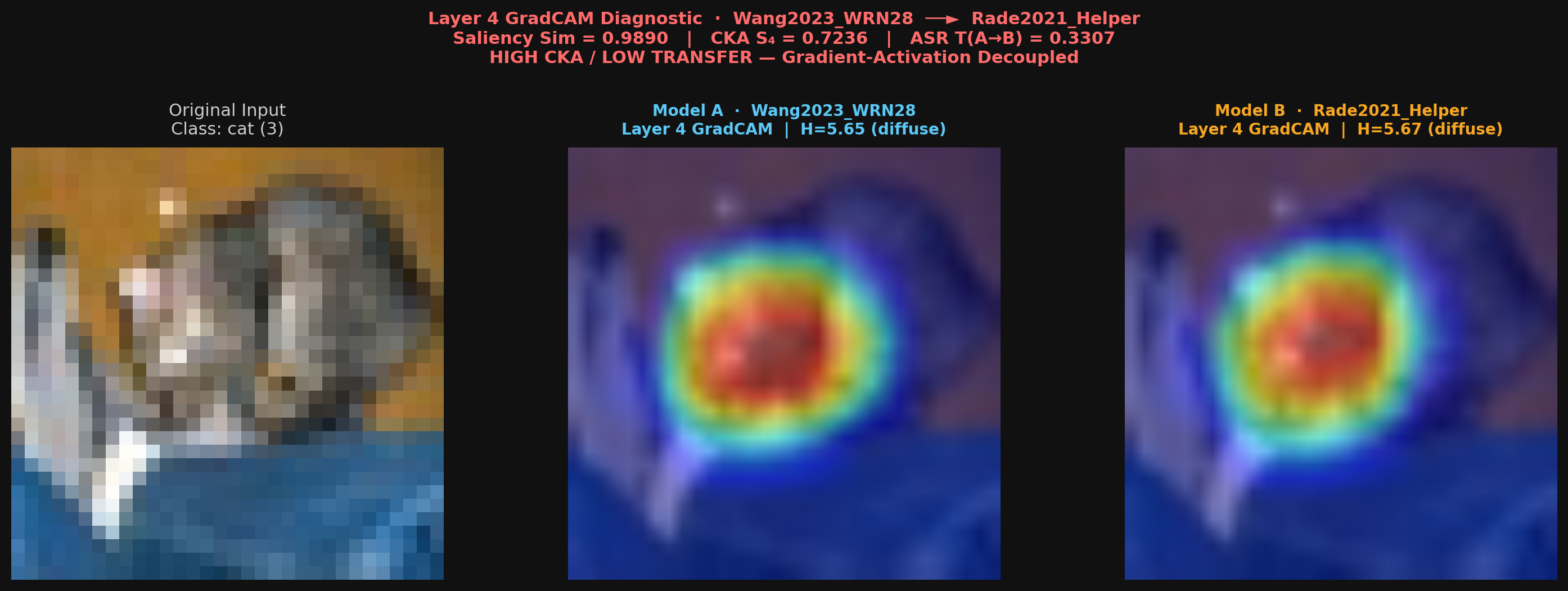}
    \includegraphics[width=0.32\columnwidth]{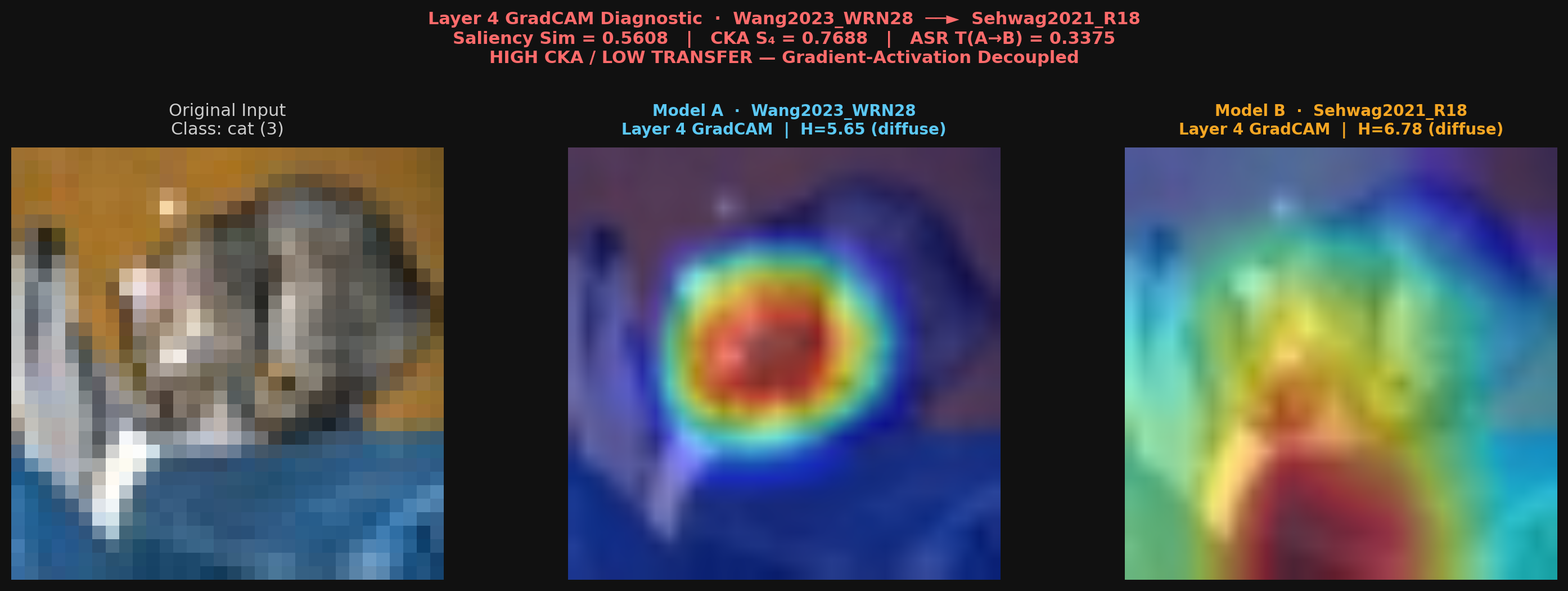}
    \includegraphics[width=0.32\columnwidth]{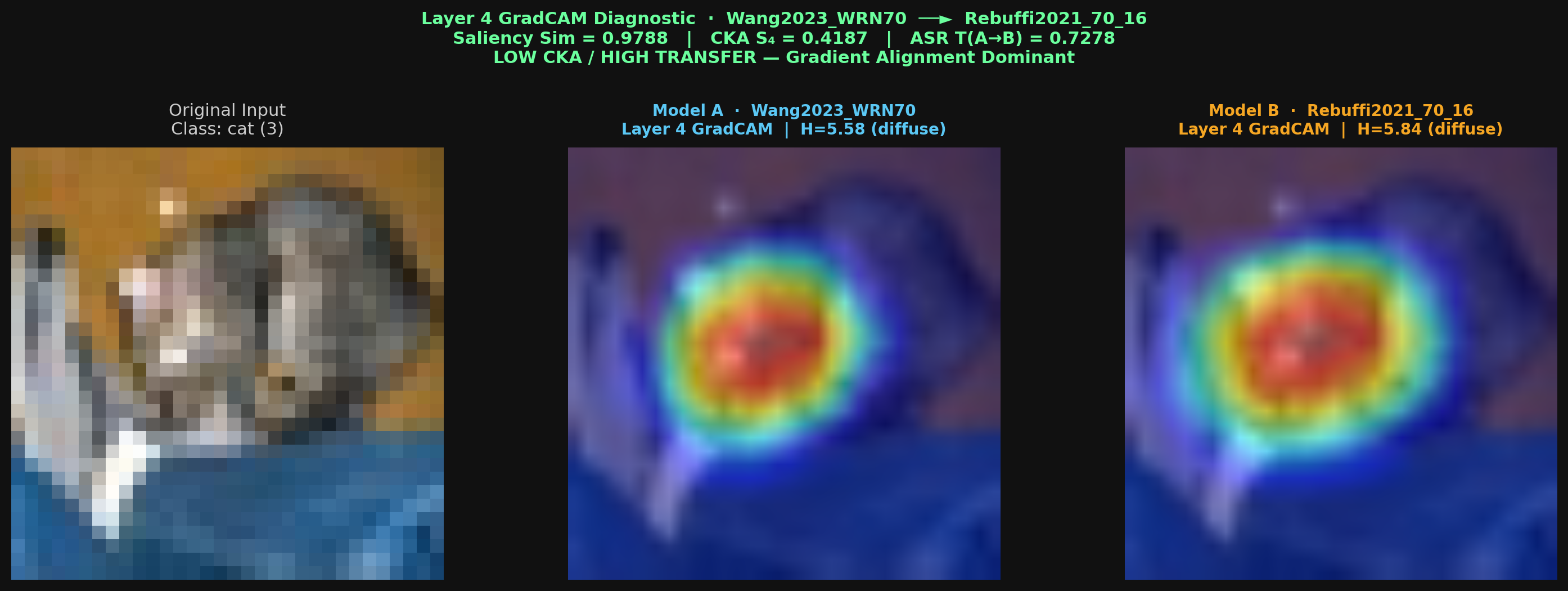}
    
    \includegraphics[width=0.32\columnwidth]{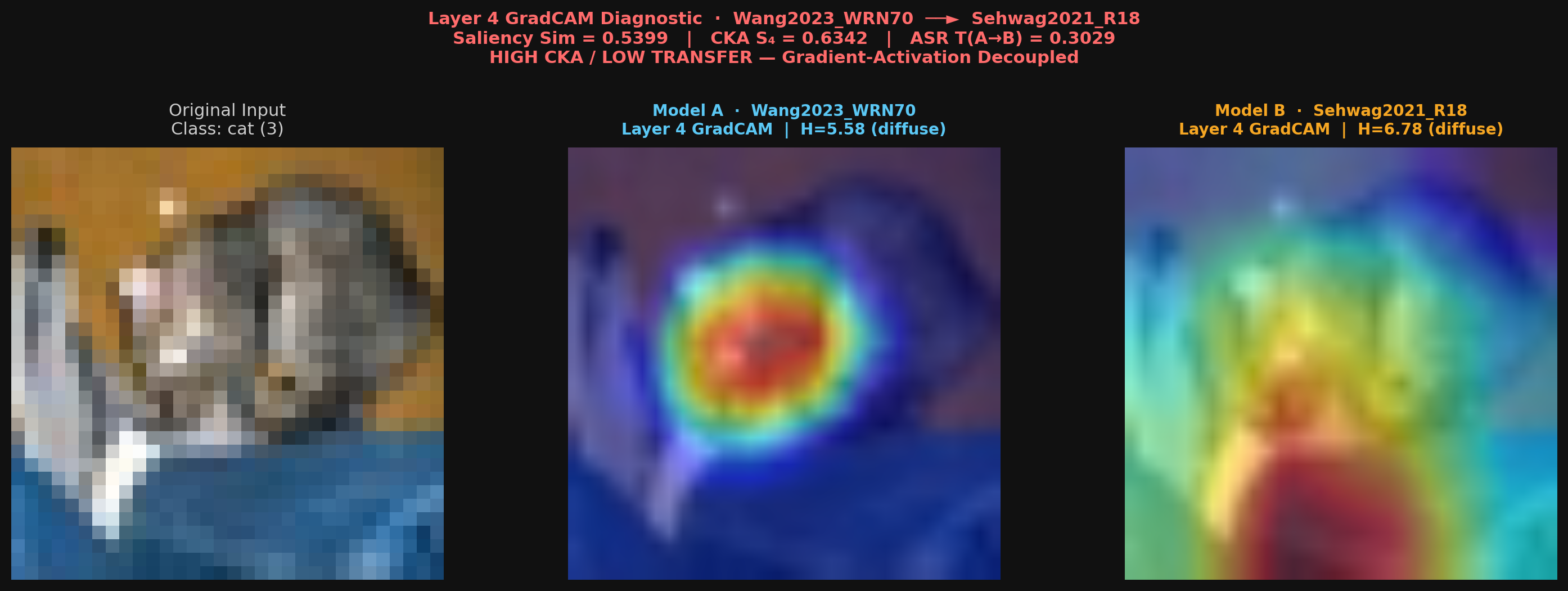}
    \includegraphics[width=0.32\columnwidth]{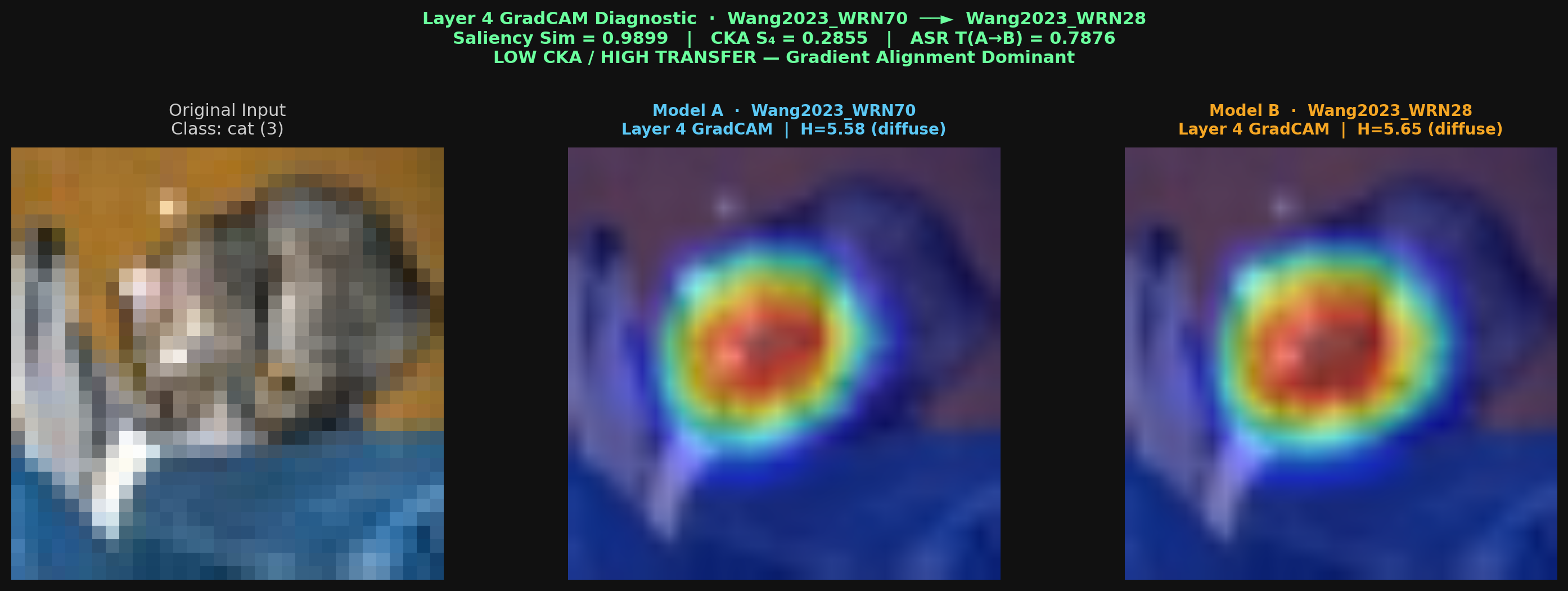}
    \caption{Representative GradCAM saliency map examples for layer 4.}
\end{figure}

\end{document}